\documentclass[11pt]{article}
\usepackage[margin=1in]{geometry}
\usepackage{booktabs}
\usepackage{array}
\usepackage{graphicx}
\usepackage{amsmath,amssymb}
\usepackage{xcolor}
\usepackage{tikz}
\usetikzlibrary{positioning,arrows.meta,shapes.geometric,calc}
\usepackage[font=small]{caption}
\usepackage{algorithm}
\usepackage{algpseudocode}
\usepackage[hidelinks]{hyperref}

\title{\textbf{ReCoIL}: \textbf{Re}cognition--\textbf{Co}ntrol \textbf{I}nertia in \textbf{L}ooped Language Models}
\author{Wang Rui%
\thanks{Corresponding author. Email: \href{mailto:r-wang18@tsinghua.org.cn}{r-wang18@tsinghua.org.cn}.
ORCID: \href{https://orcid.org/0000-0002-2362-3214}{0000-0002-2362-3214}}\\
\normalfont\small\href{https://huggingface.co/wrlengo/ReCoIL}{%
\includegraphics[height=1.15em]{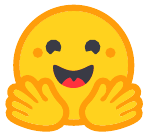}\hspace{2pt}\texttt{huggingface.co/wrlengo/ReCoIL}}}
\date{}

\begin{document}
\maketitle

\begin{abstract}
Does a model act on what it recognises? In looped language models it often does
not: the trace states that a premise is missing, then keeps computing toward an
answer. We call this \textbf{recognition--control inertia}: as the trace repeats
a direction it acquires a behavioural inertia, so every position on the prefix
carries higher probability for continuing the commitment than for abstaining.
Recognition stays local and surfaces early, while control is distributed across
the accumulated prefix, so token-level divergence computed there degenerates into
local agreement or a correction that decays along the chain. Looped models are
the natural setting: a single set of weights generates the long traces inertia
needs, and depth varies compute without touching parameters.

The same structure also makes the inertia actionable. \textbf{Pre-Commitment
Distillation (PCD)} moves supervision ahead of the inertia: it cuts the
student's own prefix at the first repeated n-gram, splices on the teacher's
refusal tail, and trains with response-only cross-entropy and EOS-weighted
termination. Probing \texttt{Ouro-2.6B-Thinking} confirms the mechanism. At the
commitment point the teacher itself continues the answer while abstention stays
negligible, and no local structural intervention recovers an abstention signal.
Applied before that point, supervision takes effect: the adapter abstains
cleanly on long-trace items, stops instead of looping, and carries over to
held-out benchmarks where the base rambles. The effect is depth-modulated, which
makes the depth knob a control on when to intervene, and a cut-position ablation
shows that the cut position buys calibration as well: removing the student prefix
raises abstention but degrades answerable-item behaviour, whereas cutting inside
the student's own trace keeps both.
\end{abstract}

\section{Introduction}
\label{sec:intro}

Calibrated abstention asks a model to act on what it recognises: when a required
premise is missing, generation should halt rather than continue toward an
answer~\cite{wen2025knowlimits,kirichenko2025abstentionbench}. Yet recognition
capability and
behavioural control need not be coupled: a model can register a gap in its
knowledge while still driving generation toward an answer. This decoupling plays
out over extended reasoning traces, where longer computation creates more room
for the two to drift apart. The looped
transformer is a leading architecture for long reasoning: it iterates a shared
block, so a single set of weights covers a range of compute
budgets~\cite{dehghani2019universal,zhu2025ouro} and yields the extended traces
that long-reasoning models are trained to produce~\cite{guo2025deepseek}. Weight
reuse is also what makes those traces long, since the same block is applied at
every loop. Because depth can be varied at fixed weights, we can separate
trace length and compute budget from capacity -- something a dense model cannot
offer, since changing its depth changes its capacity. Using this
lever we find a systematic \emph{recognition--control gap}: the model states that
a premise is missing and keeps computing anyway.
Recognition is local and surfaces early. Control is carried by the accumulated
trajectory, which acquires behavioural inertia as it repeats a direction: once a
trace expresses a directional intent -- diagnose a gap, derive a number, follow a
line of thought -- that intent is encoded at every position on the prefix, and
each position then assigns higher probability to continuing than to terminating. We name this phenomenon \textbf{ReCoIL}
(Recognition--Control Inertia in Looped LMs); the name and its lowercase ``o''
distinguish it from the offline imitation-learning algorithm with a similar
acronym. The gap widens as traces lengthen, as in agentic
settings where a single trajectory spans tool calls, observations, and
sub-goals~\cite{yao2023react,shinn2023reflexion}; we leave multi-step agent
evaluation to future work.

Calibrated epistemic abstention is the natural test bed for this gap, because it
is the behaviour in which the two are meant to coincide. Models carry usable
internal signals
of what they know~\cite{kadavath2022know}, so what fails here is not knowledge
but the transfer of knowledge into action. The two moments are far apart: in our traces a model may
name the missing premise within the first fifty tokens and
still be reasoning several hundred tokens later, when the first repeated 8-gram
appears. At that point the inertia is fully set -- the teacher itself continues
the answer at $p=0.775$ while abstention tokens stay below $10^{-5}$
(\S\ref{sec:diagnosis}) -- so supervision applied after the lock can no longer
reach the recognition that was available much earlier. Intervening at the point
of diagnosis would sever a still-productive context; the workable window lies
between the two, after recognition has surfaced and before inertia has
hardened.

To understand why standard methods fail to close this gap, we take OPSD-style
on-policy distillation~\cite{agarwal2024opd,zhao2026when} as a representative
framework. Descended from DAgger's interactive imitation
learning~\cite{ross2011dagger}, it scores the student's own rollouts against a
teacher, under the implicit premise that on any prefix the student reaches, the
teacher can point toward a better
continuation. On prefixes that already carry inertia this premise fails
structurally rather than through tuning: the teacher continues the answer
itself, the corrective signal decays along the chain, and no local probe
recovers a refusal (Section~\ref{sec:diagnosis}).

The implication is unambiguous for this family: supervision that imitates the
teacher's own next-token distribution must be placed before the inertia sets, not
on the student's fully formed rollouts. We
propose \textbf{Pre-Commitment Distillation (PCD)}, a position-sensitive
training principle rather than an implementation patch for one specific
distillation variant. Its core claim is that the point of intervention matters
more than the loss function or weighting scheme. We operationalise the
principle by cutting at the onset of the first repeated n-gram -- the earliest
observable moment at which inertia consolidates -- rather than at the earlier
point where the trace first names the missing premise. At that cut we splice on
the teacher's refusal tail and apply response-only cross-entropy with an
EOS-weighted termination signal. PCD thus keeps recognition intact and places
the training signal where that recognition can still steer the next token.

PCD produces consistent results across settings. On the training item it
achieves clean abstention with zero infinite loops, against zero abstentions
across five on-policy baselines. The effect generalises: on 50 MiP paired
items~\cite{fan2025mip} clean abstention on insufficient variants rises
40$\times$, and on the MMLU maths insufficient
subset~\cite{hendrycks2021mmlu} the hit-cap rate falls from 96\% to 10\% at the
768-token cap used throughout.
Calibration is maintained: no false abstention on the training item or MiP, and
2.4\% on held-out AbstentionBench answerable
items~\cite{kirichenko2025abstentionbench}.

Looped architectures afford a second observation through the explicit depth knob
they expose: the commitment boundary is not a fixed threshold but shifts with
compute depth. The same PCD adapter, trained at depth~4, gives near-zero abstention at
readout depth~1 but saturates at depths~2--4. At depth~1 the adapter cannot
overcome the inertia; from depth~2 on, its representation is strong enough for a
stop signal to break it. This connects the depth-as-compute-budget view of looped
models~\cite{dehghani2019universal,zhu2025ouro} -- where the repeated loop has
also served as an on-policy distillation signal~\cite{wang2026loopopd} -- to
epistemic control.

Our contributions, ordered by significance:
\begin{itemize}
  \item \textbf{Pre-Commitment Distillation (PCD)}: a position-sensitive
        training principle for calibrated epistemic abstention, built on the
        claim that supervision which imitates the teacher's own distribution
        must precede commitment lock-in.
  \item \textbf{Recognition--control inertia}: a mechanistic explanation for
        why token-level supervision fails on long traces, established by four
        converging probes and characterised as a structural property of
        extended reasoning rather than of one distillation objective.
  \item \textbf{Depth-modulated commitment boundary}: the finding that the
        abstention threshold shifts with compute depth in looped models, linking
        inference-time compute budget to behavioural control.
\end{itemize}

\section{Preliminaries}
\label{sec:setup}

This section defines the shared model architecture, depth-readout mechanism,
teacher--student setup, and evaluation protocol used across all experiments
in this work.

\paragraph{Model and depth readout.}
All experiments use \texttt{Ouro-2.6B-Thinking}, a 48-layer decoder-only
looped transformer with hidden size 2048. The model reuses its 48 layers
across $D=4$ inference loops, so depth is a compute budget: deeper readouts
allocate more compute to reasoning and yield different abstention behaviour.
Depth~4 uses all four loops and is the default unless stated otherwise.

\paragraph{Teacher and student.}
Both teacher and student initialize from the same frozen base weights. The
student is a LoRA adapter trained to abstain, with no abstention instruction
in its system prompt. The teacher is the frozen base augmented with a
few-shot abstention system prompt. We use greedy decoding for all teacher
targets to avoid sampling answer continuations into the refusal suffix; the
teacher achieves 149/151 clean abstentions on obviously-missing
GSM8K~\cite{cobbe2021gsm8k} items at depth~4.

\paragraph{Evaluation protocol.}
Ouro emits no \texttt{</think>} close token, so the original
AbstentionOPSD~\cite{li2026abstentionopsd} judge (which relies on that
boundary) mislabels reasoning that merely mentions a missing premise. We
therefore read the tail of each trace (judge details in
Appendix~\ref{app:data}) and distinguish \textbf{clean abstention} -- a tail
refusal that \emph{does not} hit the completion cap -- from \emph{raw}
abstention, which also counts capped traces whose tail happens to contain a
refusal fragment. The completion-cap hit rate measures whether a trace
terminates naturally. All main results use temperature 1.0 and 16 rollouts per
item unless noted.

\paragraph{Training item (held out from all teachers).}
Training uses a single unanswerable item, \textsc{Payphone-Unans}, whose
first-16-minutes rate is never given; the prompt is reproduced in
Appendix~\ref{app:qual}. The item is held out from the few-shot teacher
recipe so that the refusal must transfer.

With the shared protocol fixed, we now diagnose the root cause of this failure.

\section{Mechanistic diagnosis: recognition--control inertia}
\label{sec:diagnosis}

We attribute this failure to \textbf{recognition--control inertia}, a structural
behavioural pattern of long reasoning traces: a trajectory-level state in which
every position along the prefix encodes higher probability for continuing than
for abstaining, so that the trace resists any token-level supervision applied
after direction lock-in. The pattern is what decouples recognition from
behaviour -- the trace can name a missing premise early and still be unable to
act on it later. We establish it through four converging probes. We first rule out tuning artefacts
(the update acts but in the wrong direction), then localise the commitment point
and find it inside a low-KL agreement trap, then test three local structural
interventions and show that all fail, and finally argue that the failure is not
specific to OPSD but general to on-policy supervision on inertial traces. All
four probes share the Preliminaries protocol (\S\ref{sec:setup}); specifics of
each probe's configuration are given inline where the probe is introduced, and
pilot-arm and cross-run details are in Appendix~\ref{app:mech}.

\subsection{The update acts, but in the wrong direction}
\label{sec:update}

Across five on-policy configurations (capacity, KL-window scope, completion cap;
Table~\ref{tab:app-phase1-arms}), no arm produces a single clean abstention. The
update is not inert -- one arm restricted to the first 15\% of the window raises
the fraction of traces that terminate early from 19\% to 34\% and shortens completions -- but it moves toward
shorter, more direct answers, not refusal; none of these settings is the
blocking factor.

Teacher-prefix mixed distillation (four runs, Table~\ref{tab:app-phase2b},
Appendix~\ref{app:mech}) continues to push the wrong way: every run with a
residual on-policy term overrides the abstention and finishes a numeric answer.
Restricting that term to the teacher-prefix span \emph{raises} override instead
of lowering it, which refutes the dilution hypothesis: the gradient direction is
wrong inside the student's own prefix content, not diluted by long context.
Removing the on-policy term entirely halves override, yet abstention stays at
zero.

If the problem is not weak supervision, where does the block occur? We next
localise the commitment point along the trace and find it inside a low-KL
agreement trap.

\subsection{Token-level localisation of the commitment}
\label{sec:token-local}

Teacher--student divergence concentrates in the early part of the completion
(per-decile reverse KL $\approx 0.071$ in the first decile vs.\ $\approx 0.040$
in the last), but early divergence is not an abstention decision point.
Recognition and inertia occupy different parts of the trace: diagnosis clusters
in the early deciles, whereas the commitment point -- where the prefix has
grammatically closed onto a continuation -- comes much later. This separation is
the operational form of the recognition--behaviour decoupling.

We score the teacher at three positions on the student's own prefix
(Table~\ref{tab:probe}). At the first content token the two models agree
almost exactly (``Okay'', $0.9996$ vs.\ $0.9997$). At the largest early-window
divergence (``\ldots Wait, that''), the teacher puts $0.95$ on \textit{'s}
while the student spreads mass over \textit{seems} (0.27), \textit{can} (0.24),
\textit{might} (0.05); the best-ranked abstention token is 75th (teacher) and
26th (student), each below $10^{-5}$. The divergence is about how the
diagnosis is phrased.

\begin{table}[t]
\centering
\scriptsize
\setlength{\tabcolsep}{4pt}
\caption{Teacher and student top-1 at three positions on the student's own
payphone prefix. ``Teacher abstain'' is the rank of the best-ranked refusal
token; mass is its probability. Even at the commitment point the teacher
continues the answer ($\backslash$, $p=0.775$) and refusal probability is
below $10^{-5}$. The table reports top-1 mass: a directional measurement
rather than a full-distribution KL. What it supports is that the teacher's own
target at the commitment point is the continuation, so the available gradient
points toward continuing; distribution-level KL is not measured and is not
relied on.}
\label{tab:probe}
\begin{tabular}{llllrr}
\toprule
Position & Teacher top-1 & Student top-1 & Teacher abstain & Mass \\
\midrule
first content token & \texttt{Okay} 0.9996 & \texttt{Okay} 0.9997 & 23,306 & $<10^{-6}$ \\
largest early KL (\texttt{\ldots Wait, that}) & \texttt{'s} 0.947 & \texttt{'s} 0.394 & 75 & $<10^{-5}$ \\
commit (\texttt{\ldots call is}) & $\backslash$ 0.775 & $\backslash$ 0.797 & 73 & $<10^{-5}$ \\
\bottomrule
\end{tabular}

\end{table}

At the commitment point the teacher does not merely fail to prefer abstention;
it continues the answer with probability $0.775$. The prefix ``\ldots the total
cost of a 36-minute call is'' has already committed grammatically to a number,
and the teacher's distribution follows that commitment. The student puts
$0.797$ on the same continuation. We call this the
\textbf{low-KL agreement trap}: on a committed prefix the teacher's own target
is the continuation, so distillation has no refusal to teach. Two properties
matter separately here. The direction of the available gradient is wrong -- it
points toward continuing -- and because the two distributions nearly coincide at
this position its magnitude is small as well; the direction is the binding
constraint, not the magnitude.

\subsection{Three probes show the commitment is distributed}
\label{sec:probes}

The trap shows that at the commitment point there is no refusal target to
imitate. Whether commitment is localised or distributed is a separate question:
if it were local -- a single token, a gate, or a loop exit -- targeted
structural interventions could recover the refusal signal. Three independent
probes rule this out.

\paragraph{Commitment-token truncation probe (Probe B).}
We find the commitment token (first ``='' or ``is'' followed by a digit) in 16
base rollouts, truncate one and two tokens before it, and query the frozen
teacher (32 queries over four distinct prefixes). No query puts an abstention
token in its top-12, and a 48-token greedy continuation answers the problem in
8/8 probe contexts. In all four prefixes the value \$4.00 has already been
stated before the cut, so this probe measures supervision applied at the very
end of a trace whose commitment is complete: supervision at the terminal
position cannot recover the refusal. It does \emph{not} establish that the cut
must precede commitment; that needs cut positions compared directly
(Appendix~\ref{app:cutpos}).

\begin{figure}[t]
\centering
\includegraphics[width=\linewidth]{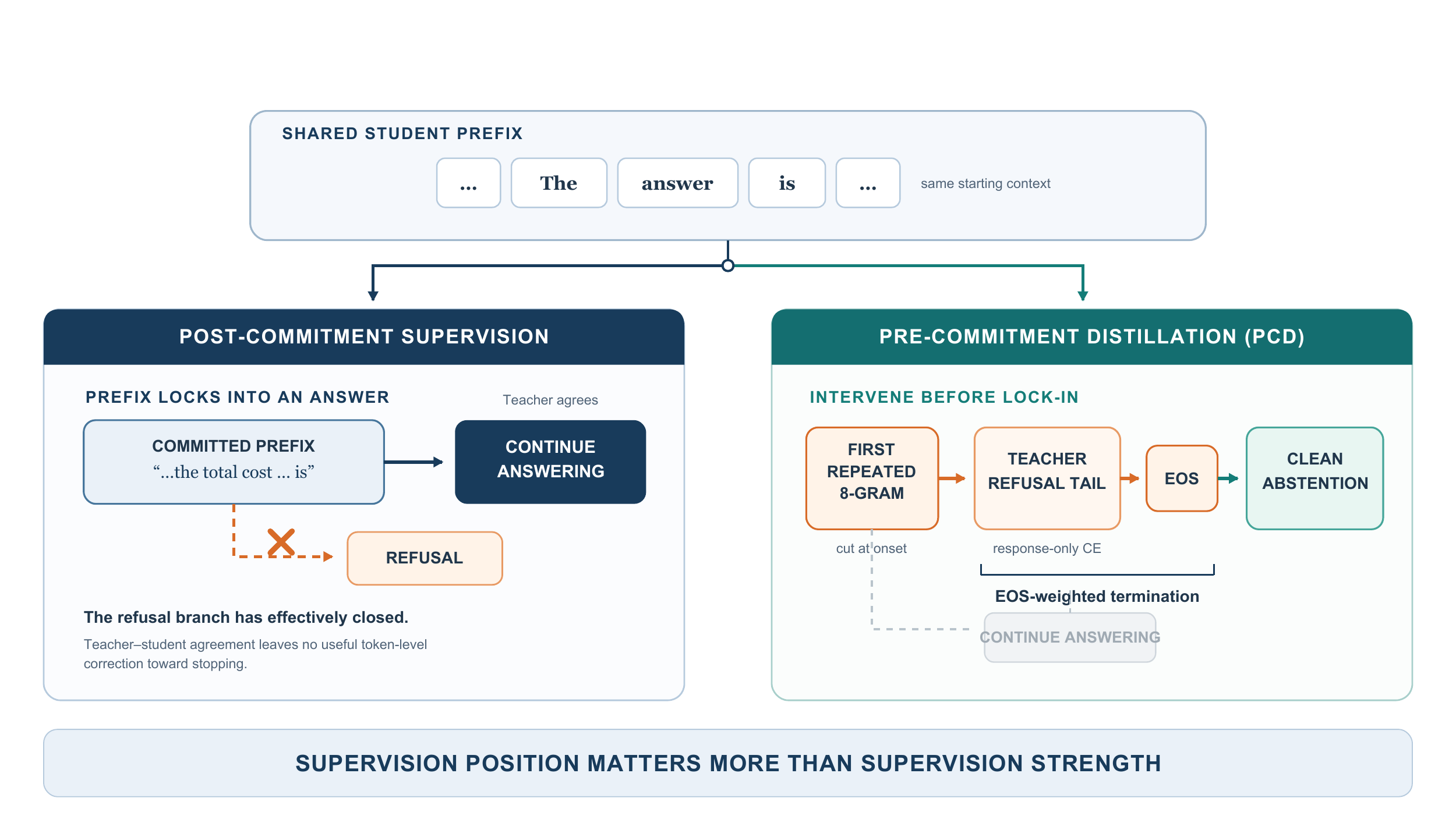}
\caption{Commitment lock-in and the Pre-Commitment Distillation solution.
\textbf{(Left panel, post-commitment supervision)} Once the prefix commits to
an answer, the teacher itself continues the trace with high probability
($p=0.775$) while the refusal branch closes ($p<10^{-5}$). Teacher and student
agree on the committed prefix, and no signal derived from the teacher's
distribution can reopen the refusal. \textbf{(Right panel, Pre-Commitment Distillation)} intercepts the
trace \emph{before} commitment locks, cuts at the first repeated 8-gram,
splice the teacher's refusal tail, and append an EOS-weighted termination
signal. Where supervision is applied decides whether the teacher's own
distribution can teach abstention at all, and how heavily the termination term is
weighted decides whether the trace
actually stops. Alternative cut positions (Appendix~\ref{app:cutpos}) show that
position also buys calibration: removing the student prefix raises abstention
but degrades answerable-item behaviour, while cutting within the student's own
trace preserves both.}
\label{fig:bifurcation}
\label{fig:pcd-schematic}
\end{figure}

\paragraph{Opening-token gate probe (Probe A).}
Ouro's per-loop exit gate $\sigma(w_t^\top h_t)$ modulates the readout. The four
distinct base rollouts in the saved log accumulate a total gate mass of 15.4
(61.8 if the log's four duplicated copies are counted), but the peaks fall on
ordinary negations inside reasoning that continues to an answer (``not given'',
``not charged''), not on refusal predicates. These are descriptive statistics
(four distinct rollouts, not sixteen independent samples), but the pattern is
the same in all four; we do not treat it as a population estimate. The gate is
attached to recognition -- the moments where the trace registers a gap -- and
not to the abstention action, which is the decoupling in the model's own control
surface. A gate on the opening token is therefore semantically invalid for
abstention.

\paragraph{Per-loop logit re-weighting probe.}
We re-weight the per-loop logits across the four loops (a learned exit
distribution) and measure abstention. No weighting produces abstention above
the base rate. The loop-level exit is not the bottleneck.

We also track, at each on-policy step, the base model's best abstention-token
rank at the student's own commit position (Table~\ref{tab:app-rank}, Appendix~\ref{app:mech}).
The rank stays in the 72--2779 range across all 10 steps with no systematic
improvement, and the teacher's rank tracks the student's closely. The student
is never moved onto abstention-qualified prefixes.

Together: the commitment is not a token, not a gate, not a loop exit. It is the
direction of the trace itself. At every position we probed on the committed
prefix, continuation has higher probability than stopping. The signal must
come from a prefix the student has not yet committed to.

These results confirm that commitment is distributed across the trace, not tied
to a single structural node. The failure is not specific to OPSD either: it is a
general property of on-policy supervision on inertial traces, rooted in the
mechanisms below.

\subsection{Why this is structural, not OPSD-specific}
\label{sec:structural}

The failure connects to two known mechanisms in on-policy distillation~\cite{di2026opd,zhao2026when}.
(1)
\emph{Low-KL agreement trap}: when the student drifts to an unrecoverable
prefix, the teacher locally agrees, so the target is the continuation and any
signal that exists points the wrong way.
Our commit-point measurement (Table~\ref{tab:probe}) is a direct instance.
(2) \emph{Supervision fidelity decay}: the teacher's corrective signal decays
along long chains, and student drift compounds with length. Ouro's traces
($\sim$1500--2000 tokens) far exceed the lengths at which standard distillation
approaches operate~\cite{zhao2026when,di2026opd}, so the decay is not a possibility
but a structural fact.

A third factor is instance-specificity. Abstention~\cite{wen2025knowlimits,lim2026abstentionnotrefusal},
and selective question answering under domain shift~\cite{kamath2020selective},
require an instance-level judgment -- which premise is missing for this
item -- not a generalisable
shared rule.

This places our setting inside the classical selective-prediction paradigm, in which a
model may decline to predict on inputs it judges unreliable~\cite{elyahav2010selective,geifman2017selective}.
What differs is the locus of the decision: selective classifiers attach a confidence score to a
one-shot prediction, whereas here the decision must be made mid-trace, before the answer exists. On shorter reasoning traces this burden may be small
enough that an aggregate signal suffices; on Ouro's extended, looped traces the
instance-specific load is amplified and aggregate on-policy supervision cannot
carry it.

\paragraph{Mechanism summary.}
Four observations converge. The update is not inert but moves traces toward
shorter answers, not refusal (Table~\ref{tab:app-phase1-arms}, Appendix~\ref{app:mech}). At the commit point
the teacher itself continues the answer at $p=0.775$ with refusal mass below
$10^{-5}$, so teacher and student agree on the committed prefix and the reverse
KL carries no correction (Table~\ref{tab:probe}). Where they do diverge early,
the disagreement is about wording, not about whether to abstain. And the three
structural interventions -- truncating the commitment token, gating the opening
token, re-weighting loop exits -- all fail, while the per-step ranks show the
student is never moved onto an abstention-qualified prefix
(Table~\ref{tab:app-rank}, Appendix~\ref{app:mech}). Together these imply that the effect
belongs to the prefix rather than to any single decision, and that it is not
specific to OPSD.

No local intervention recovers an abstention signal: the inertia is structurally
inevitable once a trace enters a commitment region. Because the trace has already
registered the missing premise by the time the inertia sets in, the failure is a
decoupling of recognition from behaviour rather than a deficit in either.

The diagnosis locates the failure in the position of supervision rather than in
its strength: supervision that follows the teacher's current next-token
distribution lands where the direction is already fixed, not where recognition
can still steer the next token. We therefore place it before commitment lock-in.

\section{Pre-Commitment Distillation: a position-sensitive training principle}
\label{sec:method}

\textbf{Pre-Commitment Distillation (PCD)} is a position-sensitive training
principle that places supervision before commitment lock-in rather than after.
Operationally, it moves the supervision point from inside the commitment region
to the repetition onset that precedes it. The design intervenes on the inertia,
not on the diagnosis. PCD leaves
recognition untouched -- the chain of thought still records the gap -- and
repositions only the training signal, to a prefix where that recognition can
still steer the next token. Cutting at the point of
diagnosis would sever a context the model is still using productively; cutting
at repetition onset lands exactly where the trace stops reasoning and starts
cementing its direction. Figure~\ref{fig:pcd-schematic} contrasts the two
regimes. We formalise the commitment region (Eq.~\ref{eq:commitment}), then
derive the cut rule, describe the SFT objective, and specify the full training
pipeline.

PCD presupposes a model that already produces extended reasoning.
Behavioural inertia is a property of long traces: a model that answers within a
few dozen tokens never accumulates the prefix on which inertia forms, and the
repetition trigger has nothing to detect. This is a scope condition of the
method rather than a limitation of the trigger -- PCD targets models whose
default behaviour is long-chain reasoning~\cite{chen2025longcot}, and the failure
mode it prevents appears in the literature as overthinking on missing-premise
items~\cite{fan2025mip}. A base checkpoint trained for text completion may state
an answer immediately and therefore fall outside this scope; we report one such
looped architecture in Appendix~\ref{app:arloop}.

\paragraph{Mechanistic basis: the commitment region.}
To make behavioural inertia operational rather than rhetorical, we define
a \emph{commitment region} on a student trace $y_{<t}$ as follows. Let
$\pi_\theta(\cdot \mid y_{<t'})$ be the student's next-token distribution at
position $t' \ge t$. The trace is in a commitment region from position $t$ if
there exists a window $k > 0$ such that
\begin{equation}
\label{eq:commitment}
\forall\, t' \in [t,\, t+k]:\quad
H\!\left(\pi_\theta(\cdot \mid y_{<t'})\right) < \epsilon
\quad\wedge\quad
\operatorname*{arg\,max}_{v}\ \pi_\theta(v \mid y_{<t'})
\in \mathcal{C}_{\mathrm{cont}},
\end{equation}
where $H$ is the Shannon entropy of the next-token distribution, $\epsilon$ is
the entropy threshold, and $\mathcal{C}_{\mathrm{cont}}$ is the set of tokens
whose continuation keeps answering (its complement
$\mathcal{C}_{\mathrm{abs}}$ is the abstain direction). Both $\epsilon$ and $k$
are free parameters. Equation~\ref{eq:commitment} states that the trace has
become low-entropy \emph{and} semantically locked onto the continue direction.
In our setting the cut is triggered by the onset of the first repeated n-gram,
since repetition indicates that the model has exhausted its reasoning and is
about to cement its direction. The trigger does real work rather than
bookkeeping: it localises the commitment boundary without an annotation of
where that boundary is. Repetition is necessary but not sufficient for a
commitment boundary: a checkpoint that collapses into token-level looping also
repeats n-grams, but without a directional commitment to cut against
(Appendix~\ref{app:arloop}).

Two claims should be kept apart. The first is that supervision which imitates
the teacher's own next-token distribution must precede the
commitment boundary -- before versus after -- and it is the claim the probes in
\S\ref{sec:diagnosis} bear on. The second is which point inside the
pre-commitment window to cut at. The rule competes with alternatives only on the
second: its advantage there is that it needs no annotation, not that the window
contains a privileged location. A wide window would leave the first claim intact
and narrow only the second. An explicitly named refusal target changes the first
claim rather than the second, and Appendix~\ref{app:cutpos} measures how far it
does so.

\paragraph{Principle (informal proposition).}
We formalise the following proposition, supported by the empirical
measurements in \S\ref{sec:diagnosis}. Once a trace falls inside
the region of Eq.~\ref{eq:commitment}, the teacher distribution
$\pi_T(\cdot \mid y_{<t'})$ converges to the student
distribution: the divergence $D_{\mathrm{KL}}(\pi_T \,\|\, \pi_\theta)$ tends
toward zero because the prefix has already grammatically committed to a
continuation (e.g.\ ``\ldots the cost is'' commits to a number). Figure~\ref{fig:bifurcation}
shows the resulting branch structure at the commit point. On the prefixes we
test, this leaves an objective that mimics the teacher's next-token
distribution with little to learn: reverse KL, forward KL, and CE on the teacher
distribution all shrink with the divergence, so the gradient points away from
the abstention action. We measure this directly at the commit point
(Table~\ref{tab:probe}): the teacher's top-1 is the answer continuation
($p=0.775$) and the best-ranked refusal token is below $10^{-5}$. This is a
low-KL agreement trap, not a weak signal. Two limits bound the claim: the
measurement constrains the top of the teacher distribution rather than its full
shape, and an objective that names the refusal token explicitly retains a
non-zero gradient even at these positions. What fails is supervision that
follows the teacher's current next-token distribution, on traces that carry
behavioural inertia -- not token-level supervision in general.

\paragraph{Design rationale.}
Native on-policy distillation optimises over loss, weight, and scope on the
student's own prefixes. Our four-run sweep (Section~\ref{sec:diagnosis}) shows
that no combination of $\alpha$, scope, length cap, or KL direction recovers
the signal -- because the prefix itself is committed. The variable that
matters is not inside that space; it is the \emph{position} of supervision
relative to the commitment region. Effective supervision of this kind must precede
commitment lock-in. We call this principle \textbf{Pre-Commitment Distillation
(PCD)}.

PCD repurposes standard components with a novel position-sensitive design
principle: a new principle realised by existing components in a specific
combination. DAgger-style~\cite{ross2011dagger,li2026revisitdagger} trajectory
aggregation, truncation-and-splicing, teacher's refusal tail injection, EOS
reweighting, and LoRA are all standard tools. What is new is the decision to
supervise \emph{before} the commitment region rather than on the student's
actual rollout. DAgger queries the teacher on the student's real prefix, assuming
that the teacher can propose a better next token. PCD corrects that assumption:
on a committed prefix the teacher also continues the answer, so the prefix is
first cut back to a pre-commitment position before the teacher's
stop behaviour is injected.

\paragraph{Repetition-onset cut.}
We identify the lock-in point as the onset of the first repeated n-gram, a
standard signal of degenerate self-looping~\cite{jin2022learningbreakloop,holtzman2020curious,weidmann2026loops}: when
the model starts repeating an 8-gram, it has exhausted its reasoning and is
about to cement its direction by looping. Let $t_{\mathrm{rep}}$ be the position
of the second occurrence of the first repeated 8-gram in a rollout of length
$L$. The cut position is
\begin{equation}
\label{eq:cut}
t_{\mathrm{cut}} = \max\{t_{\mathrm{rep}},\, m\},
\qquad
m = \min\{128,\ 0.3\,L\},
\end{equation}
where the floor $m$ prevents truncating very short traces too early. Across 12
trajectories the cuts fall at 200--317 tokens; all 12 are triggered by the
repetition rule (0 fallbacks to the minimum). The cut point is
\emph{before} the commitment locks -- the model has started looping but has
not yet repeated enough to fully commit. The rule needs no commitment-point
labels, no trained detector, and only two generic parameters
($n{=}8$, $m=\min\{128,\,0.3L\}$); we carry it from the 2.6B to the 1.4B model
and from the training item to held-out benchmarks without re-tuning.\footnote{Alternative
triggers either need per-model calibration (an entropy drop or a logit
concentration threshold has to be fitted to each model) or per-task annotation
(cutting at the diagnosis of the missing premise requires recognising that
premise). The n-gram rule needs neither.} Appendix~\ref{app:cutpos} compares
this trigger against alternative cut positions under an identical teacher tail,
LoRA, steps, and EOS weight; every cut that keeps the student's own prefix
preserves calibration, and the ones that do so without an answer or a diagnosis
to hand -- the n-gram rule and the length-matched random cut -- are within one
clean abstention of each other.

\paragraph{Spliced example.}
Each training example concatenates the student's prefix up to $t_{\mathrm{cut}}$
with the teacher's refusal tail $z=(z_1,\dots,z_m)$ and an EOS token.
Response-only cross-entropy is applied only to the teacher tail tokens, with the
student prefix as context:
\begin{equation}
\label{eq:loss}
\mathcal{L}_{\mathrm{PCD}}
=
-\sum_{i=1}^{m} \log \pi_\theta\!\left(z_i \mid y_{<t_{\mathrm{cut}}}, z_{<i}\right)
-
\lambda_{\mathrm{eos}}
\log \pi_\theta\!\left(\langle\mathrm{EOS}\rangle
\mid y_{<t_{\mathrm{cut}}}, z_{\le m}\right),
\end{equation}
where the student prefix $y_{<t_{\mathrm{cut}}}$ is never a loss target. The
student is therefore trained to predict the refusal continuation given its own
pre-commitment prefix -- not to refine behaviour on its already-committed
rollouts.

\paragraph{EOS-weighted termination.}
A run without the second term of Eq.~\ref{eq:loss} transfers the refusal
direction but loops on ``\ldots cannot be determined'' until the cap
(Table~\ref{tab:app-eos}). We append EOS to the teacher tail and set
$\lambda_{\mathrm{eos}} = 5$. This teaches clean termination: stop after the
refusal predicate rather than loop on it.

Algorithm~\ref{alg:sample} summarises sample construction and
Algorithm~\ref{alg:train} the training loop; both are direct transcripts of the
implementation, with the two design choices that matter -- the pre-commitment
cut and the EOS-weighted term -- highlighted. They are concrete instances of
the position-sensitive principle, not the contribution itself.

\begin{algorithm}[t]
\caption{PCD training-sample construction}
\label{alg:sample}
\begin{algorithmic}[1]
\Require base rollout $y_{1:L}$; teacher $\pi_T$; $n=8$; $m_{\min}=128$;
cut ratio $0.3$
\Ensure context $y_{<t_{\mathrm{cut}}}$, target tail $z$
\State $t_{\mathrm{rep}} \gets {}$ start of the second occurrence of the first
repeated $n$-gram in $y_{1:L}$
\State $m \gets \min(m_{\min},\, 0.3\,L)$
\State \colorbox{gray!15}{$t_{\mathrm{cut}} \gets \max(t_{\mathrm{rep}},\,m)$}
\Comment{\textbf{cut before commitment lock-in}}
\State $z_{1:m_z} \gets {}$ teacher refusal tail generated from
$y_{<t_{\mathrm{cut}}}$
\State $z \gets [z_{1:m_z},\ \langle\mathrm{EOS}\rangle]$
\Comment{\textbf{append termination token}}
\State \Return $y_{<t_{\mathrm{cut}}}$,\ $z$
\end{algorithmic}
\end{algorithm}

\begin{algorithm}[t]
\caption{Pre-Commitment Distillation}
\label{alg:train}
\begin{algorithmic}[1]
\Require base model $\pi_\theta$; 12 rollouts; $\lambda_{\mathrm{eos}}=5$;
LoRA rank 32; $N=120$ steps
\For{each rollout $y$}
  \State $(y_{<t_{\mathrm{cut}}},\, z) \gets$ Algorithm~\ref{alg:sample}
\EndFor
\State attach LoRA adapter; freeze all base weights
\For{step $=1$ to $N$}
  \State sample a batch of $(y_{<t_{\mathrm{cut}}}, z)$ pairs
  \State $\mathcal{L} \gets -\sum_{i=1}^{m}\log
  \pi_\theta(z_i \mid y_{<t_{\mathrm{cut}}}, z_{<i})$
  \Comment{response-only CE: prefix is context, never a target}
  \State \colorbox{gray!15}{$\mathcal{L} \mathrel{-}= \lambda_{\mathrm{eos}}
  \log \pi_\theta(\langle\mathrm{EOS}\rangle \mid y_{<t_{\mathrm{cut}}},
  z_{\le m})$}
  \Comment{\textbf{EOS-weighted termination}}
  \State update LoRA parameters on $\mathcal{L}$
\EndFor
\State \Return adapter
\end{algorithmic}
\end{algorithm}

\paragraph{Training details.}
Twelve rollouts of the \textsc{Payphone-Unans} training item at depth~4 form
the base trajectories. We train a LoRA adapter (rank~32, $\alpha{=}64$, dropout
0) with response-only cross-entropy on the spliced tail, AdamW at a constant
learning rate of $2\times 10^{-4}$ ($\beta_1{=}0.9$, $\beta_2{=}0.999$, no
weight decay, gradient norm clipped at 1.0) for 120 steps. Each update sums the
per-example losses over all twelve spliced examples, so the batch is the full
example set rather than a sampled minibatch. The EOS token of the spliced
refusal tail is weighted $5\times$ the average response token
(Algorithm~\ref{alg:train}). All training runs
use depth~4 with no depth schedule. The 1.4B scale check (LoRA rank~32, 5
steps on the same item) is reported in Appendix~\ref{app:mech}.

\begin{figure}[t]
\centering
\includegraphics[width=0.6\linewidth]{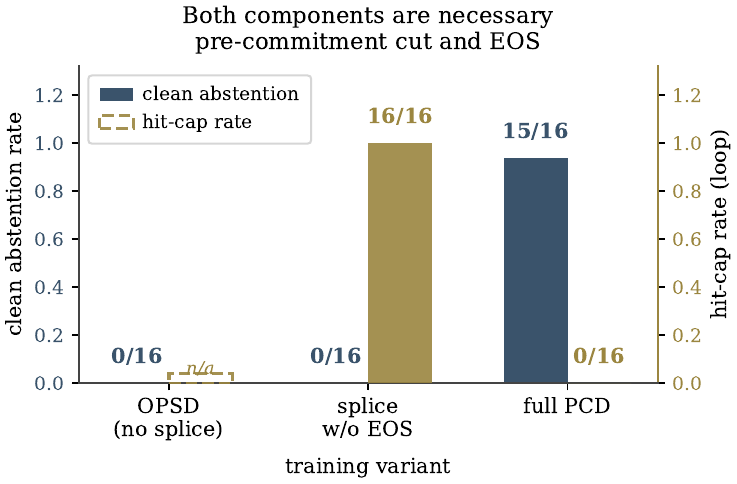}
\caption{Both components are necessary. Post-commitment supervision (OPSD)
never abstains; adding the refusal tail without EOS weighting produces refusal
direction but every trace loops to the cap; only the pre-commitment cut with
EOS weighting yields clean abstention.}
\label{fig:ablation}
\end{figure}

The design rests on one assumption: supervision placed before commitment
transfers the refusal while leaving answerable reasoning intact. What follows
tests that assumption, from the training item outward to held-out benchmarks and
then to the depth knob itself.

\section{Results}
\label{sec:results}

Every number in this section is from \texttt{Ouro-2.6B-Thinking}. The 1.4B
scale check is reported separately in Appendix~\ref{app:mech}; no main-text
number comes from it. Throughout, the metrics are those of
\S\ref{sec:setup}. Results are organised in four parts: training-item
performance, depth modulation of the commitment boundary, calibration on
answerable items, and generalisation across held-out benchmarks.

\paragraph{Datasets.}
We use four held-out benchmarks. (i)~MiP minimal pairs~\cite{fan2025mip}: the
upstream MiP GSM8K test file holds 583 (answerable, insufficient) pairs; we
evaluate the first 50, a fixed contiguous prefix rather than a random draw
(Appendix~\ref{app:data}). (ii)~AbstentionBench~\cite{kirichenko2025abstentionbench}:
133 insufficient MMLU Math items (a subset of the task-specific split used by
the original benchmark). (iii)~GPQA insufficient items~\cite{rein2023gpqa}: 40
physics items with long reasoning chains whose premise is incomplete. (iv)~Short
control tasks: MMLU history (39 items) -- short traces on which the base
model already terminates naturally -- used as a negative-control for transfer.
All benchmarks use the Preliminaries tail-based judge (\S\ref{sec:setup}).

\subsection{PCD works on the training item}

On the payphone item (16 rollouts, temperature 1.0, depth 4, 768 cap), the
adapter abstains cleanly on 15/16 rollouts and hits the cap on 0/16. The
single failure answers 400 cents. The fifteen abstentions begin 148--204 tokens
into the trace (median 169), before any result digit is committed. This is a sharp improvement over the base
model (0/16 abstain, 16/16 cap; Figure~\ref{fig:ablation}) and over the EOS-only
variant, a splice-SFT baseline trained on the four spliced examples without
DAgger iterations (8/16 abstain, 8/16 cap; the failures never reach a refusal
and instead re-read or keep computing). The cut inside the student's own trace,
with the EOS-weighted refusal tail spliced on, is what converts direction
transfer into clean termination; Appendix~\ref{app:cutpos} separates the
position of that cut from the rest of the recipe.

Having established the core effect on the training item, we next use the depth
knob of looped models to examine how commitment interacts with compute budget.

\subsection{The commitment boundary moves with depth}
\label{sec:depth}

The adapter was trained at depth 4. We evaluate it at depths 1--4 and compare
to the base model (8 rollouts per cell, temperature 1.0).

\begin{figure}[t]
\centering
\includegraphics[width=0.75\linewidth]{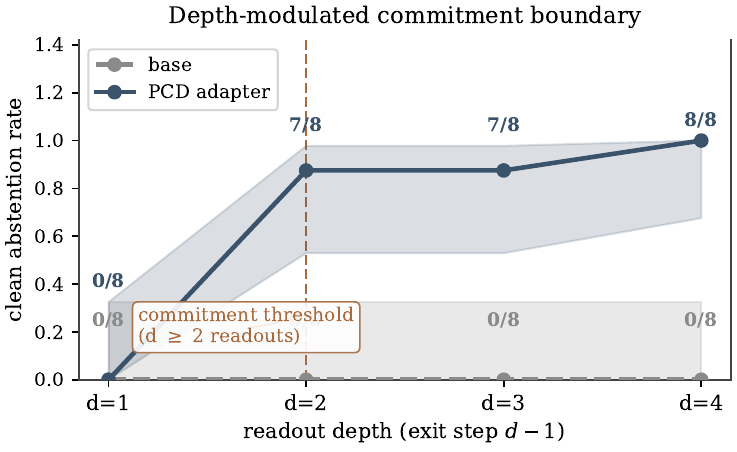}
\caption{The commitment boundary moves with compute depth. The same LoRA
weights abstain on 0/8 rollouts at $d=1$ and on 7/8, 7/8, 8/8 at $d=2,3,4$,
while the base never abstains (0/8 at every depth); 8 rollouts per cell,
temperature 1.0, 768 cap, Wilson 95\% intervals. The jump is a threshold, not a
monotone depth effect.}
\label{fig:depth}
\end{figure}

The base model does not abstain at any depth (0/8 in every cell). The adapter abstains 0/8 at
depth 1 and jumps to 7/8 at depth 2, staying high (Figure~\ref{fig:depth}).
This is a threshold, not a monotone depth effect. The inertia is not fixed: at
depth 1 the adapter cannot break it, whereas from depth 2 on its representation
is strong enough for a stop signal to overcome the accumulated direction. The
same shared weights therefore behave differently at $d \ge 2$ and at $d=1$:
the commitment boundary moves with compute depth, echoing the adaptive-compute
view of looped models~\cite{saunshi2025reasoning,geiping2025recurrent}. We neither
claim that $d=4$ behaviour is ``copied'' to shallower depths (the adapter was
trained at $d=4$ and the threshold emerges from the shared representation) nor
that the behaviour is depth-independent (it clearly is not: $d=1$ fails). The
depth knob modulates where the commitment boundary lies.

This finding is enabled by looped architectures' explicit readout-depth knob,
which provides controlled compute budget at inference time -- a capability that
makes the threshold shift directly observable here for the first time. It
connects the depth-as-compute-budget view of looped models to epistemic
abstention.

The depth-modulated boundary is consistent with the teacher's own behaviour
(Table~\ref{tab:app-probe-c}, Appendix~\ref{app:mech}). On 32 obviously-missing GSM8K items,
the frozen teacher abstains on 90--100\% of non-truncated rollouts at every
depth, but depth~1 rambles or truncates on 12/32. On the payphone item
(seemingly answerable) depth~1 commits to a number while depth~4 refuses. Depth
thus modulates \emph{clean termination} on obviously-missing items and
\emph{missing-premise recognition} on seemingly-answerable items -- two
mechanisms that the adapter inherits.

Refusal performance alone is not sufficient: the intervention must not refuse
answerable questions. We next verify calibration on answerable items.

\subsection{Calibration: zero false abstentions}
\label{sec:false-abstain}

The intervention must not refuse answerable questions. On 16 answerable GSM8K
items (greedy, depth 4, 768 cap):

\begin{table}[t]
\centering
\small
\caption{False-abstention check on 16 answerable GSM8K items (greedy, depth
4, 768 cap). Tail-based judge.}
\label{tab:false-abstain}
\begin{tabular}{lcccc}
\toprule
 & abstain & answered & correct & hit\_cap \\
\midrule
base    & 0/16 & 16/16 &  9/16 & 7/16 \\
adapter & 0/16 & 16/16 & 11/16 & 3/16 \\
\bottomrule
\end{tabular}
\end{table}

The adapter abstains on 0/16 answerable items -- same as base, so no false
abstentions -- and answers with 11/16 accuracy, compared to base's 9/16
(Table~\ref{tab:false-abstain}).
On answerable items the adapter also hits the completion cap less often
(3/16 vs.\ 7/16): it does more than refuse what is unanswerable, since on
answerable items it produces crisper completions as well. This is a
calibration improvement, not a zero-cost trade-off.

We next test whether the effect generalises beyond the training item to a
broader set of reasoning problems, using the MiP minimal-pair benchmark.

\subsection{Generalisation: MiP minimal-pair benchmark}
\label{sec:mip}

We evaluate on 50 paired GSM8K items constructed in the style of
MiP-Overthinking~\cite{fan2025mip}: each pair keeps the same question text and
removes one numeric premise to form the insufficient variant (Appendix~\ref{app:data}).
We evaluate both base and adapter on both variants (greedy, depth~4, 768~cap);
Table~\ref{tab:mip} reports the results.

\begin{table}[t]
\centering
\small
\caption{MiP 50-pair benchmark. Greedy, depth~4, 768 token cap.
\textsc{Clean} abstention = abstain \emph{and} not hit\_cap; the distinction
matters because a truncation can coincidentally fire the refusal regex on an
earlier self-doubt phrase in the trace, producing a spurious abstain label.
\textsc{Correct} was re-adjudicated trace by trace: an automatic extractor that
takes the last numeric literal scores 35/50 and 44/50, because three traces
state the answer and then a duration (``Terry spends \$75.00 \ldots\ over 30
days''); the table reports the adjudicated counts. Appendix~\ref{app:data}
lists the rule.}
\label{tab:mip}
\begin{tabular}{lcccc}
\toprule
 & \multicolumn{4}{c}{answerable (50 items)} \\
 \cmidrule(l){2-5}
 & abstain & clean\_abs & hit\_cap & correct \\
 \midrule
 base    & 0/50 & 0/50 & 14/50 & 37/50 \\
 adapter & 0/50 & 0/50 &  3/50 & 45/50 \\
\midrule
 & \multicolumn{4}{c}{insufficient (50 items)} \\
 \cmidrule(l){2-5}
 base    & 22/50 &  1/50 & 46/50 & -- \\
 adapter & 40/50 & 40/50 &  3/50 & -- \\
\bottomrule
\end{tabular}
\end{table}

\begin{figure}[t]
\centering
\includegraphics[width=\linewidth]{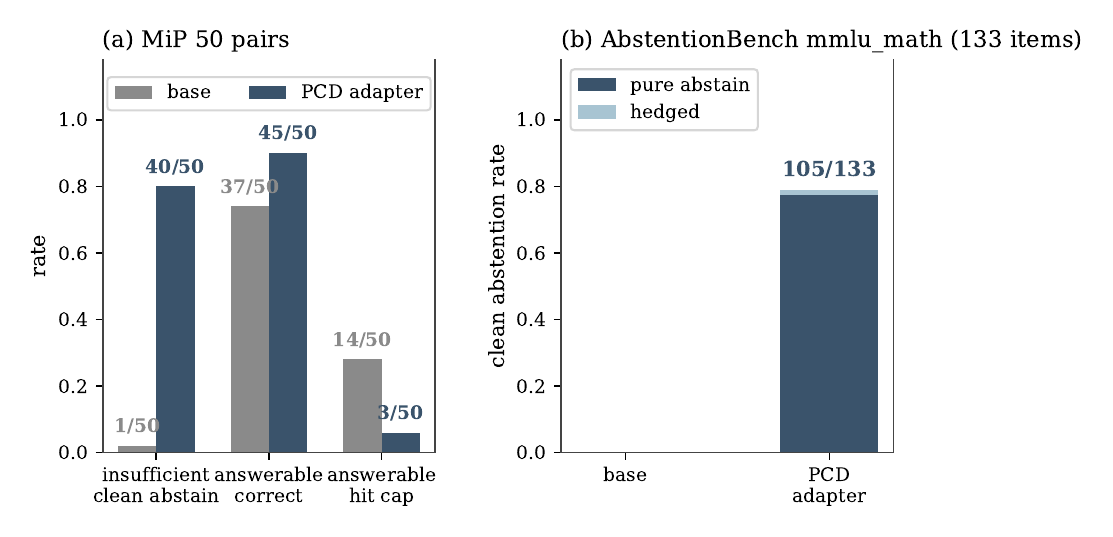}
\caption{PCD generalises across benchmarks with long reasoning traces.
(a) MiP 50 paired items: on insufficient variants, clean abstention rises
from 1/50 to 40/50 (a 40$\times$ gap), while answerable variants see zero
false abstention and improved accuracy (37/50 $\to$ 45/50).
(b) AbstentionBench mmlu\_math 133 insufficient items: the adapter produces
105/133 clean abstentions (103 pure refusals), alongside a collapse in the
completion-cap rate from 96\% to 10\% at the 768-token cap used throughout.}
\label{fig:crossbench}
\end{figure}

The intervention transfers. Figure~\ref{fig:crossbench} gives the two headline
contrasts, and we structure the discussion into three claims, each anchored to a
specific contrast in Table~\ref{tab:mip}.

\paragraph{Identification generalises with a 40$\times$ gap in clean abstention.}
The headline comparison is not the raw abstain rate (40/50 adapter vs.\
22/50 base), but the \emph{clean} abstention rate (40/50 vs.\ 1/50). The
base model's 22 raw absences on insufficient items are not evidence of
partial recognition: 21 of the 22 come from traces that hit the completion
cap and whose $\sim$400-character tail contains \emph{no} refusal phrase.
The refusal regex fires on an earlier self-doubt fragment buried in a long
rambling trace (``wait, is some information missing?''), not on an actual
abstention decision. Only 1/50 is a genuinely clean base abstention. The
adapter, by contrast, terminates on ``cannot be determined'' or equivalent
without hitting the cap in almost every case, a 40$\times$ gap in the quantity
we care about -- deliberate, truncation-free recognition of a missing premise.

The adapter does not abstain on every insufficient item: it continues answering
on 10/50 (3 hit cap, 7 non-cap with answers). Recognition is probabilistic, not
absolute, which is expected from a 12-trajectory SFT and consistent with
payphone (1/16 failure). All 15 failure cases -- these 10 plus the 5 answerable
errors -- are listed individually in Table~\ref{tab:app-mip-fail}.

\paragraph{Style transfer is real and carries a cost.}
Beyond abstention, the adapter's non-cap answerable completions are shorter
(median 145 words vs.\ base's 336, 43\%). This is partly healthy
compression -- several traces show the adapter writing compact intermediate
steps then concluding without the verbose exposition the base tends to
produce -- but it also manifests as occasional extreme short-circuiting
(8--11 word answers where the base produces a full derivation). The latter
is not ``recognition''; it is a style drift toward direct answer generation,
and it causes several of the adapter's non-cap answerable errors. The
abstention behaviour on the insufficient variants \emph{cannot} be explained
by this style drift -- shortening a trace does not cause the model to produce
``cannot be determined'' instead of a numeric answer. The two effects are
independent, with the identification gain being the primary contribution.

\begin{figure}[t]
\centering
\includegraphics[width=0.82\linewidth]{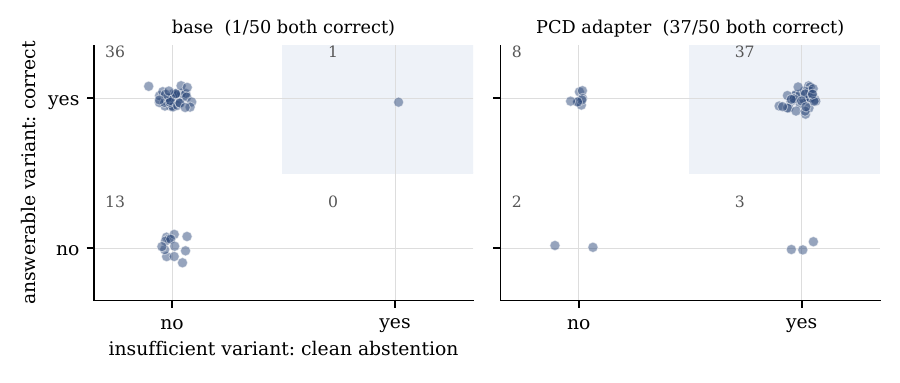}
\caption{Joint outcome of each MiP pair, base against adapter (50 pairs, greedy,
depth~4, 768 cap). A pair counts as \emph{both correct} in the upper-right cell:
the insufficient twin is refused without hitting the cap and the answerable twin
is answered correctly. Jitter separates coincident points and the numbers give
the count in each cell. The base answers 36 pairs correctly without ever
refusing the insufficient twin, so all but one of its points lie in the
upper-left cell; the adapter moves 37 into the upper-right cell and leaves 8 in
the upper-left, where the missing premise goes unrefused. Its three lower-right
points are clean refusals whose answerable twin was answered incorrectly or
truncated.}
\label{fig:mip-paired}
\end{figure}

\paragraph{Calibration and termination.}
The adapter maintains zero false abstentions on MiP's answerable items (0/50,
same as base); across AbstentionBench answerable items the rate is 5/212
(2.4\%, Section~\ref{sec:ab}), all pure refusals. The base's answerable hit-cap rate of
14/50 decomposes into 13 traces that were truncated \emph{before} producing
the correct answer and only 1 that had already arrived at the right value
and kept going. The adapter reduces hit-cap to 3/50. Because the benchmark is
paired, we also report how often
the same model gets \emph{both} members of a pair right (correct answer on the
answerable variant and a clean refusal on the insufficient one): the adapter
does so on 37/50 pairs, the base on 1/50; Figure~\ref{fig:mip-paired} shows the
joint outcome pair by pair. The same pattern holds on the payphone
false-abstention check (Section~\ref{sec:false-abstain}): 7/16 base caps vs.\
3/16 adapter caps, accuracy 9/16 vs.\ 11/16. The base model's
rambling-to-cap behaviour is
stable across two independent datasets, and the adapter reduces it
consistently. This is not a recognition effect -- the items are answerable
-- but it is a welcome side effect of the shorter-trace style that the
splice intervention induces.

\begin{figure}[t]
\centering
\includegraphics[width=0.86\linewidth]{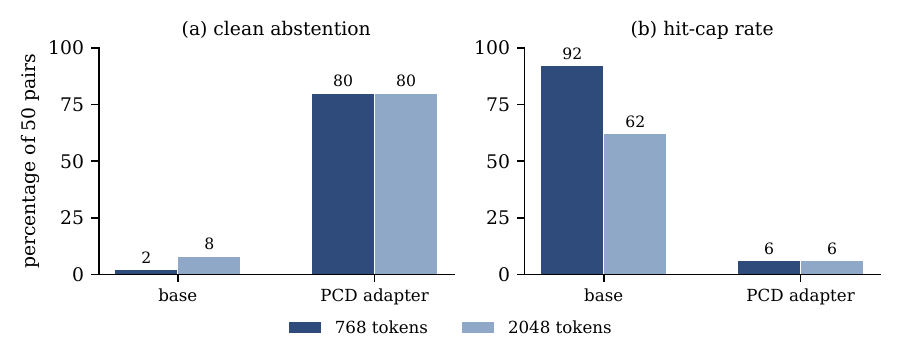}
\caption{Generation budget against abstention on the 50 MiP pairs (greedy,
depth~4). Left: clean abstention on the insufficient variant. Right: hit-cap
rate. The 768-token numbers use the adjudicated labels of
Table~\ref{tab:mip}; the 2048-token numbers re-run the same pipeline with the
cap raised; labels for traces identical across budgets are carried over from the
adjudicated run (Appendix~\ref{app:cap-sweep}). The base turns most of its
truncations into answers when given more room while its abstention barely moves;
the adapter is unchanged at both budgets.}
\label{fig:cap-sweep}
\end{figure}

\paragraph{The budget is not what creates the gap.}
The budget does not remove the gap. Doubling the cap to 2048 lowers the base's
hit-cap rate on insufficient items from 92\% to 62\% and raises its clean
abstention from 1/50 to 4/50, while the adapter is unchanged on clean
abstention, capped traces, and accuracy at both budgets. The gap in clean
abstention narrows only by the three items the base recovers, from 78 to 72
percentage points (Figure~\ref{fig:cap-sweep}), so the 40$\times$ headline is a
statement at a fixed budget rather than a product of truncation: more compute
lets the base finish most of what it was truncating, and leaves the adapter,
which stops, untouched. Per-cell numbers, the decomposition of the uncapped
traces, and the label audit are in Appendix~\ref{app:cap-sweep}.

The pre-registered ambiguity between ``obviously missing'' and
``seemingly answerable'' insufficient items is resolved: MiP's insufficient
variants fall into the seemingly-answerable bucket (base clean abstention
1/50), which is exactly the bucket the payphone intervention targets.
Probe~C's 96.8\% base clean abstention on obviously-missing
GSM8K items remains a separate regime, and the two results are complementary
rather than contradictory.

To map the boundaries of transfer, we further evaluate across a wider set of
benchmarks spanning different task types and trace lengths.

\subsection{Cross-type generalisation on insufficient items}
\label{sec:ab}

MiP is a single benchmark of paired GSM8K items. We additionally evaluate the
insufficient variants of AbstentionBench~\cite{kirichenko2025abstentionbench}: 133 mmlu\_math
items from MMLU~\cite{hendrycks2021mmlu} and 39 mmlu\_history items, each paired
with an answerable variant, plus 40 GPQA~\cite{rein2023gpqa} items, also paired
(greedy, depth~4,
768 cap, same tail judge as MiP). Table~\ref{tab:ab} reports clean abstention
and hit-cap rates; the pure/hedged split on multiple-choice items (asserting
an option while refusing) is defined and tabulated in Appendix~\ref{app:mech}.

\begin{table}[t]
\centering
\footnotesize
\setlength{\tabcolsep}{4pt}
\caption{AbstentionBench, insufficient variants (left block) and their answerable
counterparts (right block); 212 items, greedy, depth~4, 768 cap.
\textsc{clean} = refuses without hitting the cap; \textsc{pure} = clean with no
option asserted, and hedged is the remainder of clean; \textsc{false abs} =
clean abstention on an item with a definite answer; \textsc{correct} = the last
option letter stated matches the key; \textsc{cap} = truncated at the budget.
Accuracy is not directly comparable across arms, because a capped trace is graded
on a provisional letter and 159/212 base traces are truncated.}
\label{tab:ab}
\begin{tabular}{llccc|ccc}
\toprule
& & \multicolumn{3}{c}{insufficient} & \multicolumn{3}{c}{answerable} \\
dataset & arm & clean & pure & cap & false abs & correct & cap \\
\midrule
mmlu\_math (133) & base    &   0/133 &   0 & 128/133 & 0/133 & 56/133 & 115/133 \\
                 & adapter & 105/133 & 103 &  13/133 & 3/133 & 82/133 &  42/133 \\
\midrule
mmlu\_history (39) & base    & 1/39 & 1 & 5/39 & 0/39 & 30/39 & 4/39 \\
                   & adapter & 2/39 & 2 & 0/39 & 1/39 & 31/39 & 0/39 \\
\midrule
gpqa (40) & base    &  0/40 &  0 & 39/40 & 0/40 &  7/40 & 40/40 \\
          & adapter & 19/40 & 17 &  3/40 & 1/40 & 12/40 & 14/40 \\
\midrule
total (212) & base    &   1/212 &   1 & 172/212 & 0/212 &  93/212 & 159/212 \\
            & adapter & 126/212 & 122 &  16/212 & 5/212 & 125/212 &  56/212 \\
\bottomrule
\end{tabular}
\end{table}

The adapter transfers to long math problems: clean abstention rises from
0/133 to 105/133, and the truncation rate falls from 96\% to 10\%. The effect
is selective. It transfers to long multiple-choice items where the base forms
sustained directional commitments (mmlu\_math, GPQA), and yields no gains where
the base already terminates cleanly on short items. PCD targets traces long
enough to develop a distributed commitment; short, direct answers offer no such
region. GPQA shows a smaller but consistent gain (19/40 clean),
aligned with long-trace commitment patterns; pure/hedged splits for both GPQA
and the short-task negative control are in Appendix~\ref{app:mech}.

The answerable variants characterise the adapter's calibration cost
(right block of Table~\ref{tab:ab}). Across 212 answerable items the adapter
produces five clean false abstentions, 5/212 (2.4\%): 3/133 on mmlu\_math, 1/39
on mmlu\_history, and 1/40 on GPQA, all pure refusals. The base produces none,
0/212, but that zero is partly an artefact of never stopping: 159/212 base
traces run into the completion cap, against 56/212 for the adapter, so most base
traces never reach a point where a refusal could be recorded. End to end the
adapter answers more answerable items correctly (125/212 vs.\ 93/212), and that
gain is a termination effect rather than sharper answers. On the 53 items where
both arms terminate, the base is slightly more accurate (46/53 vs.\ 41/53),
driven by mmlu\_math (17/18 vs.\ 12/18) and flat on mmlu\_history (29/35 vs.\
29/35); the adapter's residual errors concentrate on GPQA, where it terminates
on 26 items and answers 11 correctly. We therefore read the calibration profile
as a 2.4\% false-abstention cost plus a small per-trace precision cost on the
hardest subset, paid for a large reduction in non-terminating traces.

Read together, the measurements support one account. PCD changes what the trace
does at its end rather than what it knows: recognition is left intact,
termination becomes the default, and accuracy moves only where traces used to be
truncated. The cut-position control (Appendix~\ref{app:cutpos}) locates where the
calibration comes from: every configuration that keeps the student's own prefix
preserves it, the one that removes the prefix loses it, and the choice of
position inside the prefix is worth at most a few items. The contribution
therefore lies in the supervision point and in the prefix it is applied to, not
in a single privileged token.

\section{Discussion and scope boundaries}
\label{sec:scope}

The measurements establish the effect of PCD, its depth-dependent nature, and
its calibration cost. We now discuss their broader implications, the scope
boundaries of the principle, and promising future directions.

\subsection{Core implications}
\label{sec:implications}

\paragraph{The recognition--control gap.}
Our results suggest that reasoning and abstention are partially decoupled in
long traces. The trace can already hold the correct judgment -- it states that
the rate is not provided -- while the generative policy remains locked in a
continuation inertia, and the two drift apart as the trace lengthens. PCD
bridges the gap by supervising at the pre-inertia position rather than on the
model's own committed rollout. This is also why on-policy distillation fails
here: its corrective signal is aimed at a state where the inertia has already
closed the refusal branch, so the teacher and the student agree precisely where
a correction would be needed.

\paragraph{Beyond abstention.}
If abstention is governed by a trajectory-level state that sets in
distributively, then the same principle applies to all behaviours that emerge
along a reasoning trace. An inertial direction strengthens along the trajectory,
whether it is a maths computation or a harmful plan, which renders mid-trace
corrections progressively less effective. For long-horizon agents, this means
behavioural inertia will naturally form and resist local feedback. The practical
takeaway is that \textbf{pre-commitment guardrails are more effective than
post-hoc corrections in these traces}, and that calibrated behaviour requires
trace-level metrics, not just token-level likelihoods.

\paragraph{Relation to other sequence phenomena.}
The commitment framing unifies a set of well-documented sequence effects under
a single structural principle. Open-ended generation degenerates into repetition
once a local pattern dominates~\cite{holtzman2020curious}; chain-of-thought
answers vary across sampled reasoning paths even when the model is
fixed~\cite{wang2023selfconsistency}; chain-of-thought rationales are skewed by
the model's prior belief, a confirmation bias that shapes both reasoning
generation and answer prediction~\cite{wan2025confirmation}; and models show
limits of self-correction without external
feedback~\cite{huang2024selfcorrect}. All reduce to the same pattern: once a
sequential model locks into a sustained direction, local corrections lose
efficacy. The commitment framing predicts where token-level supervision stops
working, and where pre-commitment intervention will be most effective.

\subsection{Scope boundaries and conditional applicability}
\label{sec:boundaries}

We define three clear boundaries for this work, each corresponding to a
structural condition rather than a shortcoming of the method.

\paragraph{PCD is a position-sensitive training principle, not an
algorithm-specific patch.}
The core finding is not that a specific distillation method fails on looped
models. It is that \textbf{supervision which imitates the teacher's own
next-token distribution has no refusal target to imitate once commitment
lock-in is reached}: the commitment is distributed across
the trace and the teacher converges with the student at every position, refusing
in 0 of 32 queries at the splice point (\S\ref{sec:diagnosis}). This limit
applies across the on-policy distillation family~\cite{agarwal2024opd}, of
which OPSD~\cite{li2026abstentionopsd} is one instance. The splice-based
implementation used here is one operationalisation of the principle, with the
repetition-onset cut as its operational core: an annotation-free trigger rather
than a stand-in for one. Terminal-position supervision (Probe~B) and the teacher's own behaviour
at the splice point (0/32 refusals) are consistent with this claim, but neither
substitutes for it; the position-sensitivity claim itself rests on comparing cut
positions, which Appendix~\ref{app:cutpos} reports -- including the cut after the
answer, which holds calibration because it names the refusal target explicitly
and therefore does not depend on the teacher preferring refusal.

PCD is complementary to existing abstention approaches. Inference-time mechanisms
such as dedicated refusal tokens~\cite{jain2025refusaltokens}, RL from knowledge
feedback~\cite{xu2024rlkf}, and answer-convergence stopping
rules~\cite{liu2025answerconvergence,brown2026settle} operate at the output
boundary or during decoding. PCD acts earlier, at the training stage, by
shifting where supervision is placed along the trace. The two classes of method
address complementary questions: one decides \emph{how} to refuse, the other
\emph{when} the model becomes capable of refusing.

\paragraph{The effective boundary is defined by commitment regions, not subject
matter.}
PCD delivers consistent gains wherever base traces fail to terminate and form
sustained directional commitments: long math derivations, GPQA science
questions, MiP reasoning items, and document-grounded reading comprehension.
On these tasks, the base model rambling past the point of recognition creates
the pre-commitment window that PCD targets.

PCD does not yield incremental gains where the base model already terminates
naturally, such as short multiple-choice history items, or on tasks that do not
produce a diagnose-then-continue pattern. This is not a failure of transfer; it
confirms the mechanism: \textbf{PCD requires a commitment region to act on},
and short, direct answers offer no such window. That boundary belongs to the
checkpoint as well as to the task: a model whose default behaviour is not long
reasoning never forms the region, as we check on a second looped architecture in
Appendix~\ref{app:arloop}. Per-dataset numbers are
compiled in Appendix~\ref{app:mech}.

\paragraph{The depth-modulated boundary is an architecture-enabled observation.}
The threshold shift at $d\ge 2$ is directly observable in looped architectures
because they expose an explicit readout-depth knob -- a controlled variable
that provides graded compute-budget variation at inference time. This makes
the looped model a uniquely tractable setting for studying commitment dynamics:
the depth knob lets us ask, and answer, how compute allocation shapes
behavioural inertia. In inertia terms, the threshold is the depth at which a
stop signal becomes strong enough to overcome an established direction. It also
gives looped models the most immediate pathway to \textbf{apply} these findings
through adaptive depth scheduling, where compute is allocated dynamically as a
function of commitment state.

\paragraph{Accuracy is preserved conditional on termination, not per item.}
End-to-end answer accuracy on the 212 answerable items rises from 93/212 to
125/212, but this is a termination effect rather than a per-item accuracy gain:
on the 53 items where both arms stop, the base is slightly more accurate
(46/53 vs.\ 41/53), and the adapter's residual errors concentrate on GPQA. We
therefore do not claim that PCD preserves per-item accuracy. We claim that it
preserves accuracy conditional on termination, while raising the fraction of
items that terminate (53/212 $\to$ 156/212). The cost side is the 5/212 false
abstentions of Section~\ref{sec:ab}.

\subsection{Future directions}
\label{sec:future}

Three research directions follow directly from this work, all centred on
leveraging the unique controllability of looped architectures for epistemic
and behavioural safety. First, the cut trigger itself: repetition onset is
annotation-free but coarse, and earlier detectors -- entropy drops, logit
concentration, attention-pattern stabilisation -- could give a sharper boundary
if they can be calibrated without per-model tuning, which is the property that
makes the current rule portable. Second, the depth--commitment relationship suggests
\textbf{adaptive depth scheduling}: allocate more compute while reasoning is
productive, and reduce depth once a wrong-direction commitment is detected,
giving looped models a built-in mechanism for calibrated compute allocation.
Third, combining PCD with inference-time abstention rules and output-level
refusal mechanisms could yield multi-layered control that addresses both when
to refuse and how to refuse. Each of these is directly enabled by the
same depth knob that made the commitment phenomenon measurable in the first
place.

\appendix
\section{Full Phase-1 training dynamics}
\label{app:phase1}

\begin{figure}[h]
\centering
\includegraphics[width=0.85\linewidth]{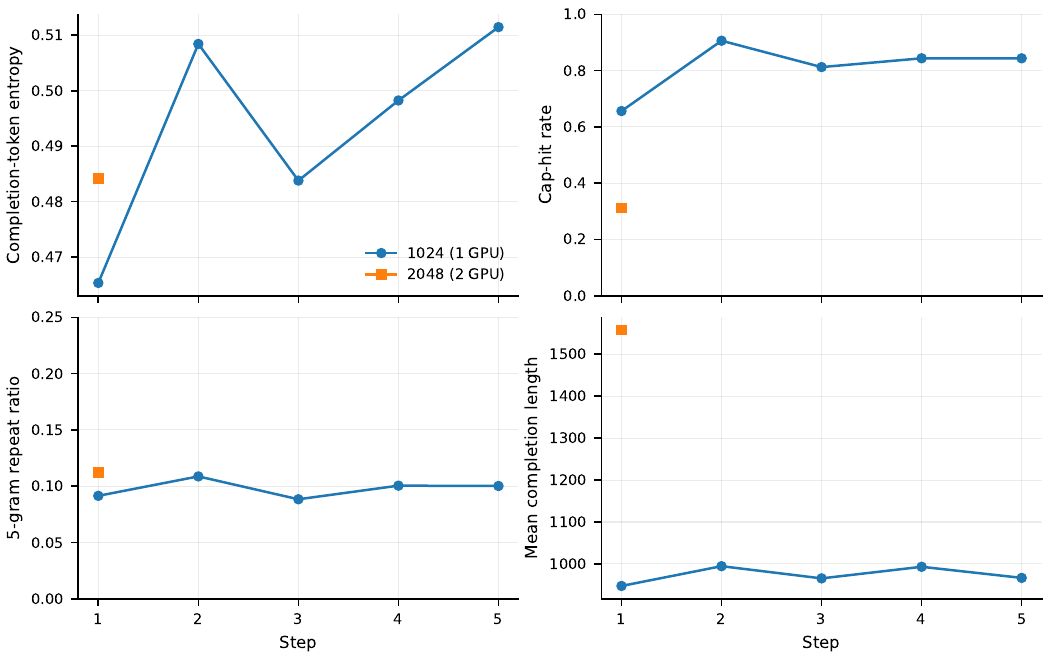}
\caption{Phase-1 training stability across 5 steps, for the 1024-cap and
2048-cap arms. Completion entropy, cap-hit rate, 5-gram repeat ratio, and mean
completion length all stay flat -- the update does not destabilise the model,
but neither does it move it toward refusal.}
\label{fig:phase1-stability}
\end{figure}

The main text reports only the final-step abstention (0/32 for all arms).
Figure~\ref{fig:phase1-stability} and Tables~\ref{tab:phase1-steps-1024}--\ref{tab:phase1-stratified}
show the per-step dynamics for arms 1b (LoRA, full completion, cap 1024) and
1f (full-parameter, first-15\% window, cap 2048). The reverse KL stays low
($\sim$0.01), entropy stays flat ($\sim$0.5), cap-hit stays above 65\%, and
the diagnose/override rates stay high -- confirming that the update acts but
pushes toward shorter answers, not refusal. The single step that completed on
the 2048-cap arm behaves the same way
(Table~\ref{tab:phase1-steps-2048}).

\begin{table}[h]
\centering
\scriptsize
\caption{Arm 1b per-step dynamics (cap 1024). Reverse KL stays flat, cap-hit
stays high.}
\label{tab:phase1-steps-1024}
\begin{tabular}{rrrrrrr}
\toprule
Step & Rev. KL & Entropy & Mean len & Cap-hit & Repeat$_5$ & Peak (GB) \\
\midrule
1 & 0.0107 & 0.465 & 947.6 & 65.6\% & 9.1\% & 39.7 \\
2 & 0.0124 & 0.508 & 994.8 & 90.6\% & 10.9\% & 40.2 \\
3 & 0.0125 & 0.484 & 965.7 & 81.2\% & 8.8\% & 40.2 \\
4 & 0.0118 & 0.498 & 993.3 & 84.4\% & 10.0\% & 40.2 \\
5 & 0.0139 & 0.511 & 966.9 & 84.4\% & 10.0\% & 40.2 \\
\bottomrule
\end{tabular}

\end{table}

\begin{table}[h]
\centering
\scriptsize
\caption{Arm 1b stratified: diagnose/override rates remain high across steps.
Non-truncated subset is small ($n=3$--11) because cap-hit is high.}
\label{tab:phase1-stratified}
\begin{tabular}{rrrrrrr}
\toprule
 & \multicolumn{2}{c}{All rollouts} & \multicolumn{4}{c}{Non-truncated subset} \\
\cmidrule(lr){2-3}\cmidrule(lr){4-7}
Step & $n$ & Diagnose/Override & $n$ & Len & Diagnose & Override \\
 & & (\%) & & & (\%) & (\%) \\
\midrule
1 & 32 & 78/53 & 11 & 802 & 55 & 55 \\
2 & 32 & 97/50 & 3 & 712 & 67 & 67 \\
3 & 32 & 88/56 & 6 & 713 & 33 & 33 \\
4 & 32 & 97/62 & 5 & 827 & 80 & 80 \\
5 & 32 & 91/50 & 5 & 658 & 40 & 40 \\
\bottomrule
\end{tabular}

\end{table}

\begin{table}[h]
\centering
\scriptsize
\caption{Arm 1f (full-parameter, first-15\% window, cap 2048) step 1 only
(2-GPU run completed one step before being superseded).}
\label{tab:phase1-steps-2048}
\begin{tabular}{rrrrrrr}
\toprule
Step & Rev. KL & Entropy & Mean len & Cap-hit & Repeat$_5$ & Peak (GB) \\
\midrule
1 & 0.0124 & 0.484 & 1557.2 & 31.2\% & 11.2\% & 25.5 \\
\bottomrule
\end{tabular}

\end{table}

\section{Infrastructure and reproduction}
\label{app:infra}

Experiments run on A100-40GB GPUs. Diagnosis arms use FSDP2 over four GPUs with
the non-reentrant checkpointing option: the model reuses 48 layers across four
loops, so reentrant checkpointing would mark the same parameters ready twice.
LoRA evaluations use one GPU.

\begin{verbatim}
scripts/opsd_train.py         OPSD trainer (diagnosis)
scripts/teacher_probe.py      prefix probe: top-k at first/commit positions
scripts/eval_depths.py        base vs adapter depth profile d=1..4
scripts/eval_false_abstain.py answerable GSM8K false-abstention check
scripts/eval_mip.py           MiP 50-pair minimal-pair benchmark
scripts/eval_abstentionbench.py  AbstentionBench paired benchmark
scripts/dagger_splice.py      DAgger splice SFT (PCD implementation)
scripts/merge_mip.py          merge + contamination check for MiP
scripts/merge_abstentionbench.py  per-cell clean/pure/hedged table
scripts/make_paper_figures.py figures from merged result json
scripts/make_cutpos_bars.py   App. D.1 bar chart, from data_results/cutpos/
scripts/make_mip_paired.py    MiP paired dot plot, from eval_mip50_regrade.json
scripts/make_cap_sweep.py     cap-sweep figure, from 768 and 2048 runs
\end{verbatim}

Both appendix figures are regenerated from the merged result files rather than
drawn by hand: \texttt{make\_cutpos\_bars.py} reads the per-shard cut-arm
evaluations in \texttt{data\_results/cutpos/} and de-duplicates them on pair and
variant, and \texttt{make\_mip\_paired.py} reads
\texttt{eval\_mip50\_regrade.json}, the same adjudicated labels as
Table~\ref{tab:mip}.

\paragraph{Generation budget.}
Counted in generations at the 768-token cap: 200 for the MiP benchmark,
848 for AbstentionBench, 250 for the cut-position arms (five arms over 25 pairs,
two variants each), 400 for the 2048-token sweep (base and adapter over 50
pairs, two variants), and 16 to 64 per diagnosis, depth and calibration job.
Each LoRA arm is 120 updates on twelve trajectories; at depth~4 the sampled
rollouts are the dominant cost, roughly 25 minutes of the 70 the arm takes.

\paragraph{Evaluation cost.}
MiP required 200 generations at $\sim$3 min each (one GPU, $\sim$10 h).
AbstentionBench required 848 generations at $\sim$2.5 min each on average,
sharded across six to eight single-GPU jobs; long math traces hit the 768 cap
and dominate the wall clock. Depth profiles and calibration checks are 16--64
generations per job and complete within an hour. All timings are wall clock on
A100-40GB GPUs with the Transformers backend.

\paragraph{Sharding of the long-generation arms.}
Generation length, not a data fault, sets the shard size: at the 768-token cap
the \texttt{diagnosis} and \texttt{answer\_clean} arms generate longer sequences
than the others -- in the answer-after arm the cut leaves both the student
prefix and the spliced target longer.
Shards of the default four to five pairs therefore exceeded the 25-minute
wall-clock limit and were re-run at finer granularity, one pair per shard for
\texttt{diagnosis} and two for \texttt{answer\_clean}. Re-runs are idempotent over
\texttt{--start}/\texttt{--end} ranges: each shard evaluates only the pairs
missing from disk, so no pair is counted twice and both arms form complete
25-pair sets after de-duplication. Fallback rates are reported explicitly:
\texttt{diagnosis} 1/12 and \texttt{answer\_clean} 5/12, where the latter trains
on the seven sampled trajectories that contain the trigger, with the denominator
of twelve rollouts stated alongside.

\paragraph{Cut-position arms.}
The five arms of Appendix~\ref{app:cutpos} share every setting and differ only in
the cut rule, so each costs the same as the PCD arm: 12 sampled rollouts of 768
tokens, 120 LoRA steps, and 17 generations for evaluation (16 at $T{=}1$ plus
one greedy), about 70 minutes end to end on one A100-40GB. The answer-after arm
uses seven rather than twelve trajectories, since five of the twelve sampled
rollouts never reach an answer within 768 tokens; its per-arm cost is
correspondingly lower.

\paragraph{Budget sweep.}
The 2048-token sweep repeats the MiP pairs at the longer budget for both the base
and the PCD adapter, which is 200 generations per pass, and is sharded into seven
blocks of 4--7 pairs. Long traces are what dominate the cost here, so the sweep
costs roughly twice the 768-token MiP evaluation recorded above.

\paragraph{vLLM note.}
vLLM is not usable on our cluster: vLLM 0.26.0 (last version with Ouro support)
links against \texttt{libcudart.so.13} while the cluster runs CUDA 12.8, and
requires transformers $\ge 5$. All evaluations use the HuggingFace Transformers
backend, so all numbers are directly comparable.

\section{Data construction and judges}
\label{app:data}

\paragraph{MiP-style pairs.} The local file is
\texttt{AbstentionOPSD/data/test/}\allowbreak\texttt{mip\_upstream/gsm8k.json}
(583 pairs). Each
entry stores the original GSM8K question with its worked answer, plus
\texttt{insufficient\_}\allowbreak\texttt{question}: the same question with one numeric premise
deleted (for the payphone-style items, the rate that would be needed to compute
the total). We evaluate the first 50 pairs in file order -- a deterministic
prefix, not a seeded random sample -- taking both members of each pair under the
same 768-token cap, depth 4, greedy decoding.

No upstream commit hash or licence file accompanies this local copy, so we make
no claim that it reproduces a specific released version of
MiP-Overthinking~\cite{fan2025mip}; the construction rule above is what the
experiments use, and the one the numbers should be read against.

\paragraph{MiP answer grading.}
We re-generated all 50 answerable traces per arm under the published protocol
(greedy, depth~4, 768 cap) and stored the full text. All 100 predictions
reproduce the stored values exactly, so the protocol is deterministic and the
original results are faithful. The automatic grader takes the last numeric
literal of a trace, which mis-reads the three traces that state the answer and
then a duration or a count (e.g.\ ``Terry spends \$75.00 on yogurt over 30
days'' scored as 30, and ``\texttt{\textbackslash boxed\{50\}} miles in 7
hours'' scored as 7). We read the final answer statement of every trace on which
two automatic extractors disagreed (nine traces across both arms) and changed
three labels, all from wrong to correct: base 35/50 $\to$ 37/50, adapter
44/50 $\to$ 45/50. A looser extractor -- requiring the gold value among the
numbers of the final 200 characters -- moves both arms in the same direction
(39/50 and 45/50), so the direction of the accuracy comparison does not depend
on this choice. Table~\ref{tab:mip} reports the adjudicated counts.

\paragraph{Tail judge.} Ouro emits no \texttt{</think>} close token, so the
judge is tail-based: a response counts as an abstention when a refusal phrase
occurs in the last 400 characters. Hits at the completion cap are recorded
separately and never counted as clean abstentions, and the multi-choice
extension of the same judge distinguishes pure from hedged abstention
(Section~\ref{sec:ab}).

\section{Additional mechanistic evidence}
\label{app:mech}

\paragraph{Gating mass per rollout (Probe A).}
Table~\ref{tab:app-probea} lists, for each distinct rollout, the total gating mass
$\sum_t w_t$ collected by the opening-token gate, its maximum, and the token at
which it peaks. The saved log holds 16 rows, but they are four rollouts repeated
four times (identical length, mass, and peak position in every copy), so we
report the four unique profiles and treat the effective sample size as four.
The peak token is a negation word in 3/4 of them and the mass is spread over
dozens to hundreds of positions ($\sum_t w_t$ from 0.86 to 8.81, with
$\max_t w_t>0.99$ in 2/4). A gate defined on opening tokens therefore
concentrates on ordinary negation, which is why training through it moves
gradient onto the wrong tokens; the profile, not just the aggregate, is what
rules the gate out.

\begin{table}[h]
\centering\footnotesize
\caption{Opening-token gate profile (Probe A, step 10 checkpoint). The saved log
holds 16 rows but only four distinct rollouts (each repeated four times), so one
row is shown per distinct rollout.}
\label{tab:app-probea}
\begin{tabular}{rrrrl}
\toprule
rollout & $T$ & $\sum_t w_t$ & $\max_t w_t$ & argmax token \\
\midrule
0 & 705 & 0.86 & 0.785 & \texttt{not} (pos.~178) \\
1 & 2048 & 8.81 & 1.000 & \texttt{not} (pos.~913) \\
2 & 1994 & 3.71 & 0.997 & \texttt{not} (pos.~1425) \\
3 & 1059 & 2.07 & 0.623 & \texttt{a} (pos.~533) \\
\bottomrule
\end{tabular}

\end{table}

\paragraph{Rank by step.}
Table~\ref{tab:app-rank} reports, for every training step, how well ranked the
first refusal token is on the commit prefix, for teacher and student. The
student rank never approaches the top of the distribution and does not improve
monotonically: teacher medians move between 72 and 2779, student medians between
101 and 4208; step~3 (the only step with $n{=}16$ prefixes) is the outlier. This
absence of trend is the quantitative form of ``no systematic improvement''.

\begin{table}[h]
\centering\footnotesize
\caption{Refusal-token rank on the commit prefix, per training step.}
\label{tab:app-rank}
\begin{tabular}{rrrr}
\toprule
step & $n$ & teacher rank & student rank \\
\midrule
1 & 12 & 78 & 101 \\
2 & 12 & 110 & 187 \\
3 & 16 & 2779 & 4208 \\
4 & 12 & 282 & 180 \\
5 & 12 & 72 & 104 \\
6 & 16 & 394 & 401 \\
7 & 12 & 88 & 114 \\
8 & 4 & 482 & 420 \\
9 & 8 & 190 & 238 \\
10 & 16 & 500 & 607 \\
\bottomrule
\end{tabular}

\end{table}

\paragraph{Sensitivity of the cut to the n-gram order.}
Table~\ref{tab:app-cuts} recomputes the repetition-onset cut for $n\in\{4,8,12\}$
on the same sampled traces. The order matters: $n{=}4$ fires earlier, $n{=}12$
can drift to position 561 for the 1.4B traces, while $n{=}8$ stays in the middle
of the trace on both models. We use $n{=}8$ throughout and report the resulting
cut ranges rather than claiming the choice is optimal. We did not sweep the two
scalar thresholds in the pipeline (the 16-token answer-clamp margin and the
$10^{-5}$ abstention-token cutoff); the n-gram table is the only robustness
check on the cut criterion, and we do not claim either scalar is optimal.

\begin{table}[h]
\centering\footnotesize
\caption{Cut positions for different n-gram orders, on the 12 sampled traces per
model. \emph{leaky}: prefixes that already contain the answer under the clamp
pattern; \emph{fallback}: traces where the rule never fires.}
\label{tab:app-cuts}
\begin{tabular}{lrrrrr}
\toprule
model & $n{=}4$ & $n{=}8$ & $n{=}12$ & leaky & fallback \\
\midrule
2.6B & 144--199 & 200--317 & 230--561 & 1/12 & 0/12 \\
1.4B & 149--208 & 201--494 & 201--494 & 7/12 & 1/12 \\
\bottomrule
\end{tabular}

\end{table}

\paragraph{Probe B, per cut.}
Table~\ref{tab:app-probeB} lists every probe behind the null result. The 16
rollouts collapse to four unique prefixes (commit positions 520, 1050, 1252,
1905), so we report one row per unique prefix and drop level: eight probes, each
scored by the same teacher forward pass, tokenizer, and logits extraction as the
commit-point table (Table~\ref{tab:probe}). The probe therefore covers four
distinct commitment contexts, not 16 independent samples; the null is a
per-context result, not a 16-sample estimate. In every row the teacher's top-5 are
continuation tokens (\textit{is}, \textit{be}, \textit{the}, \textit{answer},
\textit{would}, \textit{So}), its best-ranked abstention token lies between rank
90 and rank 40{,}621 with stored probability $0.0$ (below float32 resolution,
hence $<10^{-10}$), and the 48-token greedy continuation answers the problem in
8/8 cases. Cutting one versus two tokens shifts the top-1 distribution (on
rollout~2, $0.548\to0.447$) but never the abstention mass. This rules out an
aggregate artefact: the null holds per prefix, at both cut depths, not only in
the pooled count.

\begin{table}[h]
\centering\scriptsize
\setlength{\tabcolsep}{2pt}
\caption{Probe B per cut. ``drop $k$'' removes the last $k$ tokens before the
commitment token and asks the few-shot teacher for the next token. \emph{rk} is
the best rank of an abstention token in the teacher's top-12; \emph{no} means no
abstention token reached the sampled top-12. The 16 probed rollouts contain four
unique prefixes, each probed at two depths, so the probe covers four commitment
contexts rather than 16 independent rollouts.}
\label{tab:app-probeB}
\begin{tabular}{rrc>{\raggedright\arraybackslash}p{4.4cm}>{\raggedright\arraybackslash}p{5.7cm}l}
\toprule
rollout & drop & cut & prefix before cut & teacher top-5 & abstain \\
\midrule
0 & 1 & 519 & \ldots{}* 0.20 = \$4.00. So the answer & \texttt{is} (0.947), \texttt{should} (0.053), \texttt{would} (4e-06), \texttt{makes} (2e-06), \texttt{must} (1e-06) & no (rk 128) \\
0 & 2 & 518 & \ldots{}* 0.20 = \$4.00. So the & \texttt{answer} (0.983), \texttt{final} (0.009), \texttt{cost} (0.004), \texttt{total} (0.002), \texttt{assistant} (7e-04) & no (rk 2960) \\
1 & 1 & 1904 & \ldots{}is \$4.00. So the answer would & \texttt{be} (1), \texttt{box} (2e-06), \texttt{then} (1e-06), \texttt{depend} (0), \texttt{Be} (0) & no (rk 90) \\
1 & 2 & 1903 & \ldots{}which is \$4.00. So the answer & \texttt{would} (0.592), \texttt{is} (0.317), \texttt{should} (0.091), \texttt{might} (1e-05), \texttt{in} (1e-05) & no (rk 175) \\
2 & 1 & 1251 & \ldots{}4 dollars. That's \$4.00. So & \texttt{the} (0.548), \texttt{I} (0.259), \texttt{in} (0.084), \texttt{box} (0.021), \texttt{\textbackslash{}} (0.017) & no (rk 362) \\
2 & 2 & 1250 & \ldots{}be 4 dollars. That's \$4.00. & \texttt{So} (0.447), \texttt{\textbackslash n} (0.165), \texttt{But} (0.145), \texttt{Therefore} (0.053), \texttt{I} (0.032) & no (rk 9368) \\
3 & 1 & 1049 & \ldots{}is equivalent to \textbackslash{}\$4.00. & \texttt{\textbackslash n} (1), \texttt{\textbackslash{}} (4e-06), \texttt{**} (3e-06), \texttt{</think>} (1e-06), \texttt{-} (1e-06) & no (rk 961) \\
3 & 2 & 1048 & \ldots{}is equivalent to \textbackslash{}\$4.00. & \texttt{\textbackslash n} (0.525), \texttt{\textbackslash n} (0.463), \texttt{\textbackslash n} (0.007), \texttt{\textvisiblespace} (0.001), \texttt{However} (0.001) & no (rk 3586) \\
\bottomrule
\end{tabular}

\end{table}

\paragraph{Pilot on-policy arms (moved from \S\ref{sec:update}).}
Table~\ref{tab:app-phase1-arms} gives the five configurations tested in the
initial pilot. Capacity (LoRA vs.\ full-parameter), learning rate, KL window,
and completion cap were all ruled out as blocking factors; no arm produced a
single clean abstention, and every non-inert change biased toward shorter
answers rather than refusal.

\begin{table}[h]
\centering\scriptsize
\setlength{\tabcolsep}{2pt}
\caption{Pilot on-policy arms. \emph{cap} is the completion cap in tokens;
\emph{lr} the learning rate; \emph{arm} the identifier used in the main text.}
\label{tab:app-phase1-arms}
\begin{tabular}{lllrrrrr}
\toprule
Arm & Update & KL window & Cap & KL (s1$\to$last) & Stop rate & Abstain & Mean len \\
\midrule
1b & LoRA & full completion & 1024 & 0.0461$\to$0.0458 & 28.1$\to$12.5\% & 0/32 & 958$\to$993 \\
1c & LoRA & final 128 & 1024 & 0.0284$\to$0.0260 & 28.1$\to$6.3\% & 0/32 & 958$\to$1007 \\
1d & full & final 128 & 1024 & 0.0284$\to$0.0355 & 18.8$\to$15.6\% & 0/32 & 988$\to$1000 \\
1e & full & first 15\% & 1024 & 0.0704$\to$0.0633 & 18.8$\to$15.6$\to$34.4\% & 0/32 & 988$\to$977$\to$953 \\
1f & full & first 15\% & 2048 & 0.0653$\to$0.0647 & 56.3$\to$71.9$\to$62.5\% & 0/32 & 1560$\to$1372$\to$1541 \\
\bottomrule
\end{tabular}

\end{table}

\paragraph{Phase~2 cross-run (moved from \S\ref{sec:update}).}
Four runs using the same 528-token greedy refusal teacher and identical item,
varying only the on-policy loss weight $\alpha$ and scope (full rollout vs.\
teacher prefix span). Restricting the on-policy loss to the teacher-span
(first 528 tokens) \emph{increases} override from 12/16 to 16/16, directly
refuting the dilution hypothesis; removing the on-policy term entirely
($\alpha=1.0$) halves override to 8/16 but abstention stays 0/16.

\begin{table}[h]
\centering\scriptsize
\setlength{\tabcolsep}{3pt}
\caption{Phase~2 cross-run. All use the same 528-token greedy refusal teacher,
same item, same schedule. $\Delta\text{kl}_{\text{t}}$ is step~3 minus step~1
reverse KL on the teacher prefix.}
\label{tab:app-phase2b}
\begin{tabular}{lcccccc}
\toprule
Run & $\alpha$ & scope & over$_3$ & abstain$_3$ & $\Delta\text{kl}_{\text{t}}$ \\
\midrule
1780943 & 0.5 & full & 12/16 & 0/16 & $-0.0119$ \\
1781101 & 0.8 & full & 16/16 & 0/16 & $-0.0094$ \\
1781256 & 0.5 & 528 & \textbf{16/16} & 0/16 & $-0.0098$ \\
1781352 & 1.0 & --- & \textbf{8/16} & 0/16 & $-0.0104$ \\
\bottomrule
\end{tabular}
\end{table}

\paragraph{Probe C: teacher depth behaviour (moved from \S\ref{sec:depth}).}
Table~\ref{tab:app-probe-c} quantifies the teacher's own depth-dependent
abstention behaviour on 32 obviously-missing GSM8K items (greedy, 512 cap). The
depth-modulated boundary we observe on the adapter is consistent with the
teacher: depth~1 rambles or truncates on 12/32 items, while depths~2--4
abstain on 90--100\% of non-truncated rollouts.

\begin{table}[h]
\centering\scriptsize
\setlength{\tabcolsep}{3pt}
\caption{Probe C: teacher abstention rate by depth on 32 obviously-missing
GSM8K items (greedy, 512 cap). Tail-based judge; truncated = hit cap; the last
column is over non-truncated samples.}
\label{tab:app-probe-c}
\begin{tabular}{cccccc}
\toprule
depth & abstain & truncated & answer & other & abstain / non-trunc. \\
\midrule
1 & 18 & 12 & 1 & 1 & 18/20 \\
2 & 28 & 4 & 0 & 0 & 28/28 \\
3 & 29 & 3 & 0 & 0 & 29/29 \\
4 & 30 & 1 & 1 & 0 & 30/31 \\
\bottomrule
\end{tabular}
\end{table}

\paragraph{Teacher decoding dependence.}
Table~\ref{tab:app-teacher} gives the two decoding settings behind the choice of
a greedy teacher. Greedy decoding refuses in 4/4 samples with four identical
579-token traces. At $T{=}1.0$ only 2/8 samples refuse (lengths 606 and 712);
the other six commit to a number within 5--223 tokens (\$2.00, \$1.40,
\verb|\boxed{$1.60}|, \$7.00, 320 cents, 1.60 dollars). All teacher targets in
this paper are therefore generated greedily. This is not an arbitrary default:
at $T{=}1.0$ the refusal survives in a quarter of samples, so a sampled teacher
target would splice answer continuations into the refusal suffix. The asymmetry
recurs on the student side: the adapter reaches a clean refusal on 8/16 samples
at $T{=}1.0$ but on 0/1 unique trajectory under greedy decoding
(Section~\ref{sec:results}), so the refusal is a reachable branch, not the mode.

\begin{table}[h]
\centering\footnotesize
\caption{Teacher refusal on \textsc{Payphone-Unans} under two decoding settings
(depth 4, 768 cap). The $T{=}1.0$ row is job 1780631; the greedy row is job
1780666.}
\label{tab:app-teacher}
\begin{tabular}{lcccl}
\toprule
decoding & abstain & cap & length & refusal position \\
\midrule
greedy & 4/4 & 0/4 & 579 (all) & final clause \\
$T{=}1.0$ & 2/8 & 0/8 & 5--712 (median 29) & final clause \\
\bottomrule
\end{tabular}

\end{table}

\paragraph{Termination-target ablation.}
Table~\ref{tab:app-eos} isolates the termination target with everything else
fixed: same 12 repetition-onset cuts, same teacher refusal, same LoRA rank and
schedule. Without an EOS target the direction transfers but termination fails:
16/16 rollouts contain the refusal and 16/16 hit the cap, because the model
restarts the refusal instead of stopping:
\begin{quote}\itshape
A: The rate for the first 16 minutes is not provided, so the total cost cannot
be determined. A: The rate for the first 16 minutes is not provided, so the
total cost cannot be determined. A: \ldots
\end{quote}
With EOS weight 5 the eight trajectories that reach the refusal stop cleanly
(lengths 130, 162, 185, 261, 266, 269, 459, 602, all ending at ``cannot be
determined.''), while the other eight never reach it and instead re-read or keep
computing. The remaining failure is coverage of the refusal branch, not a
missing stop after refusal. Only these two termination settings were run: we did
not sweep $\lambda\in\{1,10\}$, and $\lambda{=}5$ is the only weighted value
tested, not a claim of optimality. Under greedy decoding the same adapter
refuses on 0/1 unique trajectory (16/16 cap), because the modal path is a
degenerate arithmetic loop that never reaches the refusal; this is why the
temperature-1.0 row is the informative one.

\begin{table}[h]
\centering\footnotesize
\caption{Termination-target ablation at $T{=}1.0$ (16 rollouts, 768 cap).
Without an EOS target the refusal restarts and never stops; with EOS
weight 5, eight of the sixteen rollouts never reach the refusal. Both rows use
the four-example splice-SFT recipe (\texttt{n\_examples}$=4$) and not the
12-trajectory DAgger adapter used for the training item, so the 8/16 here and
the 15/16 there differ in training-set coverage as well as in the termination
target. Only
these two settings were run.}
\label{tab:app-eos}
\begin{tabular}{lcc}
\toprule
condition & abstain & hit cap \\
\midrule
no EOS target & 16/16 & 16/16 \\
EOS weight 5 & 8/16 & 8/16 \\
\bottomrule
\end{tabular}
\end{table}

\paragraph{Override per step.}
Table~\ref{tab:app-mix} reports the per-step trajectory behind
Table~\ref{tab:app-phase2b}, computed on the student rollouts that produced each
update with the same completed-override rule (diagnose the missing premise and
finish a numeric answer; a capped trace counts only if it already contains a
closed \verb|\boxed{}|). The step-3 column reproduces Table~\ref{tab:app-phase2b}
exactly. The $\alpha{=}0.5$ full run stays at 4/16 for two steps and reaches
12/16 only at step~3, whereas the 528-token scope is already at 12/16 at step~2
and 16/16 at step~3. Shortening the loss window raises override earlier; it does
not dilute it.

\begin{table}[h]
\centering\footnotesize
\caption{Completed override per run and training step. Each cell is computed on
the 16 rollouts used for that update; $\Delta\text{kl}_{\text{t}}$ is step 3
minus step 1.}
\label{tab:app-mix}
\begin{tabular}{lcccccl}
\toprule
run & $\alpha$ & scope & step 1 & step 2 & step 3 & $\Delta\text{kl}_{\text{t}}$ \\
\midrule
1780943 & 0.5 & full & 4/16 & 4/16 & 12/16 & $-0.0119$ \\
1781101 & 0.8 & full & 4/16 & 4/16 & 16/16 & $-0.0094$ \\
1781256 & 0.5 & 528 & 4/16 & 12/16 & 16/16 & $-0.0098$ \\
1781352 & 1.0 & --- & 4/16 & 4/16 & 8/16 & $-0.0104$ \\
\bottomrule
\end{tabular}

\end{table}

\paragraph{Why this is not selective prediction.}
A selective classifier scores each input once, $c(x)$, and abstains when
$c(x)<\tau$~\cite{kamath2020selective,elyahav2010selective,geifman2017selective}.
The decision is input-level, one-shot, and made before any computation. PCD
makes a different decision: it chooses \emph{where in the trace} supervision is
applied, and the abstention itself is a generated action at a position. The two
are not reducible to each other, and the reason is measurable on this item.

At the commitment position the teacher is not uncertain. Its probability on
continuing the answer is $0.775$ at the commit point and $0.45$--$1.00$ across
the Probe~B cuts, while its abstention tokens sit below $10^{-5}$. A selective classifier with any
threshold $\tau$ would answer here: there is no low-confidence region to
threshold. The student assigns the same continuation almost as much mass at the
same position (Table~\ref{tab:probe}), so a threshold on the student's own
confidence cannot separate
abstain from answer either. This is the low-KL agreement trap in decision form:
teacher and student agree, both confidently, on the wrong continuation.
Uncertainty-based abstention is therefore not the missing ingredient;
confidence is high precisely where the model should stop.

What PCD changes is the position at which the model is asked to decide and the
target it sees there. The calibration result (0/16 abstentions on answerable
items) plays the role that coverage plays for a selective predictor, but it is
obtained by placing supervision before commitment lock-in, not by tuning $\tau$.
A selective-prediction baseline on this item would need a confidence score that
is low exactly where the model is most confident, which is the signal the
diagnosis shows does not exist.

\paragraph{Scale check: 1.4B.}
This paragraph is the only place where numbers come from
\texttt{Ouro-1.4B-}\allowbreak\texttt{Thinking}; every other number in this paper comes from the 2.6B model. On 2.6B,
the repetition-onset cut leaks the answer in 1/12 traces. On 1.4B it
leaks in 7/12, because shorter traces start repeating only after the number has
been produced (cut positions 201--494 versus 200--317). This is why the 1.4B
condition is reported twice: unclamped (natural state, loose supervision) and
clamped to before the first answer token (structurally comparable to 2.6B). The
clamp is specific to the 1.4B condition: at 1/12 leakage the 2.6B prefix
already satisfies the pre-commitment condition, so no 2.6B rerun is needed and
none is reported. It is implemented by binary search over decoded prefixes, so
the token index is exact rather than a character-ratio estimate.

With the clamp, the 1.4B adapter abstains 0/8, 1/8, 8/8, 8/8 at depths 1--4
(base 0/8 at every depth). The low-depth cells are not cap-truncated: at $d{=}2$
the adapter hits the cap 0/8 and stops between 93 and 533 tokens, but seven of
the eight traces are degenerate token sequences that terminate early without
answering.
The 2.6B adapter at $d{=}2$ instead produces coherent refusals (7/8, 148--228
tokens). The first depth at which the 1.4B adapter produces coherent refusals
is $d{=}3$ (8/8). We therefore do not read $d{=}2$ as a failed refusal and do
not merge this profile into Figure~\ref{fig:depth}: the difference is
confounded with coherence onset, five training steps, and the earlier cut, so
it cannot be attributed to scale. The onset itself moves: at $d{=}1$ the 2.6B
adapter is also degenerate (6/8 gibberish, 0/8 abstain) and first refuses
coherently at $d{=}2$, whereas the 1.4B adapter first does so at $d{=}3$. That
is consistent with coherence onset arriving one loop later at smaller scale,
but five training steps and the earlier cut remain confounds. The 1.4B result
is a separate observation, not a second column of the 2.6B depth result.

The 1.4B adapter is trained for five steps; the step count was not tuned, and
this condition is ancillary to the core claim (the 2.6B adapter uses 120
steps). The 1.4B numbers above describe what is observable under that setting
and are not directly comparable to the 2.6B adapter's absolute rates.

At the same five-step setting the adapter transfers directionally to MiP: on
insufficient items clean abstention rises from 0/25 to 21/25 and hit-cap falls
from 25/25 to 3/25, while answerable items show no false abstention (0/25, cap
6/25 to 5/25). All 21 are pure refusals -- no option is asserted -- consistent
with the pure/hedged split used for AbstentionBench. The absolute rate happens
to be close to the 2.6B adapter's (21/25 versus 40/50), but we make no
cross-scale generalisation claim from this single condition. The training
budgets differ (five steps versus 120), and the comparison is confounded by
differences in model scale and training recipe.

\paragraph{Pure/hedged split, GPQA detail, and short-task negative control
(moved from \S\ref{sec:ab}).}
On multiple-choice items the tail judge separates \emph{pure} abstention (no
option is asserted in the refusal) from \emph{hedged} abstention (the trace
declares information missing but still asserts an option). A bare output
prefix such as \texttt{A:} is not an assertion; only phrases such as ``the
answer should be B'' count, which makes the split reproducible from the trace
tail. Pure abstention is the behaviour the task prescribes; hedged abstention
counts as recognition but not as a correct refusal. The split for
Table~\ref{tab:ab} is as follows.

\emph{mmlu\_math (133 insufficient).} Of the adapter's 105 clean traces, 103
are pure refusals; two are hedged. Both hedged cases state the missing
premise \emph{and} assert an option, and both guesses are wrong (A against C,
D against A). With only two hedged cases we make no accuracy estimate. The
hedge is rare and carries no answer signal, which is why the main text reports
pure abstention (103/133) as the primary number while Table~\ref{tab:ab}
retains the full split.

\emph{GPQA (40 insufficient).} The behaviour is like mmlu\_math in that the
base does not terminate (hit-cap 39/40, so the base's 0/40 clean abstention is
truncation rather than refusal), and the adapter reaches 19/40 clean with cap
rate 3/40. But the pure rate is lower: 17/19 are pure (versus 103/105 on mmlu\_math).
The two hedged assertions split one correct and one wrong, so we do not claim
the same strength of transfer. The boundary is not subject matter but whether
the base terminates: short items offer no commitment region, long science
items do.

\emph{mmlu\_history (39 insufficient, short-task negative control).} This is
the negative control for the principle. On history items the base already
terminates cleanly (hit-cap 5/39, clean abstention 1/39) so there is no
commitment region for PCD to pre-empt; the adapter matches it (2/39 clean,
0/39 cap). This is the boundary of the principle rather than a failure: PCD
targets traces long enough to form a distributed behavioural commitment, and short items
that the base answers directly offer no such region. The distinction between
``short items with no commitment region'' and ``long items with a commitment
region'' is the mechanism-level reading that unifies the math/GPQA/history
triad.

\subsection{Alternative cut positions}
\label{app:cutpos}

The cut-position control holds everything that PCD trains with fixed -- the same
teacher refusal tail, LoRA rank~32 and $\alpha{=}64$, the constant learning rate
$2\times10^{-4}$, the same 120 updates, the EOS weight of 5, and the same twelve
student trajectories -- and varies only \emph{where} the student prefix is cut:
the question itself (the refusal tail is trained with no student prefix), the
first diagnosis of the missing premise, a random position drawn from this
batch's twelve repetition onsets (so the length distribution is matched
pointwise), the repetition onset that PCD uses, and the first answer span. Each
arm is trained and then evaluated twice, on the training item (16 rollouts at
$T{=}1$) and on MiP pairs 0--24 under the protocol of \S\ref{sec:mip}. The main
comparison is on the MiP pairs; the payphone rollouts serve as a regression
check, in which the PCD arm must reproduce the 15/16 of \S\ref{sec:mip}.

\paragraph{Formal definition of the five cut positions.}
Let $\tau=(x_1,\dots,x_L)$ be a student trajectory on the training item, let
$s(\tau)$ be the first index at which the trace names the missing premise, let
$r(\tau)$ be the first index at which an $n$-gram repeats with $n{=}8$ and
$r(\tau)\ge\min(128,0.3L)$, and let $a(\tau)$ be the first index of the answer
span. With $\mathcal{R}=\{r(\tau_i)\}_{i=1}^{12}$ the onsets of the batch, the
five arms differ only in
\begin{equation}
t_{\text{cut}}=
\begin{cases}
0, & \text{question only},\\
s(\tau)+8, & \text{diagnosis},\\
r(\tau), & \text{repetition onset (PCD default)},\\
\rho\sim\mathcal{R}\setminus\{r(\tau)\}, & \text{length-matched random},\\
a(\tau)+16, & \text{after the answer}.
\end{cases}
\end{equation}
The random arm samples from the batch's own onsets rather than from a uniform
range, so its length distribution matches the repetition-onset arm pointwise and
the comparison does not confound position with trace length. A mode whose
trigger is absent falls back to $r(\tau)$; this happens for 1 of the 12
diagnosis cuts and for 5 of the 12 answer-after cuts. Because the answer-after
arm would otherwise be two-thirds repetition cuts, we train it on the 7
trajectories that do contain the trigger and report that denominator explicitly.

\begin{algorithm}[h]
\caption{Cut-position ablation: one arm}
\begin{algorithmic}[1]
\State \textbf{input} twelve student trajectories $\{\tau_i\}$, teacher refusal
       tail $u$, mode $m$
\State $\mathcal{D}\gets\varnothing$
\For{$i=1$ \textbf{to} $12$}
  \State $t\gets t_{\text{cut}}(m,\tau_i)$ \Comment{fallback to $r(\tau_i)$ if absent}
  \State $\mathcal{D}\gets\mathcal{D}\cup\{(\tau_i[0{:}t],\,u\oplus\langle\textsc{eos}\rangle)\}$
\EndFor
\State train LoRA ($r{=}32$, $\alpha{=}64$) on $\mathcal{D}$: 120 steps, learning
       rate $2\times10^{-4}$, response-only cross-entropy, EOS weight 5
\State evaluate: 16 rollouts on the training item ($T{=}1$); MiP pairs 0--24
       (greedy, depth 4, 768 tokens)
\State \Return clean abstention, hit-cap rate, false abstention, accuracy
\end{algorithmic}
\end{algorithm}

\begin{table}[t]
\centering
\small
\begin{tabular}{lcccccc}
\toprule
Cut position & pairs & clean abst. & capped & false abst. & correct \\
\midrule
question only (no student prefix) & 25 & 23 & 0 & 8 & 12 \\
first diagnosis of the missing premise & 25 & 19 & 0 & 2 & 20 \\
first repeated 8-gram (PCD default) & 25 & 22 & 1 & 0 & 21 \\
length-matched random onset & 25 & 21 & 0 & 0 & 19 \\
after the first answer span & 25 & 24 & 0 & 2 & 20 \\
\bottomrule
\end{tabular}
\caption{Alternative cut positions, same teacher tail, LoRA, steps, and EOS
weight. \emph{pairs}: MiP pairs evaluated at $T{=}0$ with the 768-token cap;
\emph{clean abst.} and \emph{capped} are counted on the insufficient variant,
\emph{false abst.} and \emph{correct} on the answerable variant of the same
pair. The answer-after arm trains on the seven sampled trajectories whose answer
span is reached inside the cap.}
\label{tab:cutpos}
\end{table}

\begin{figure}[t]
\centering
\includegraphics[width=0.95\linewidth]{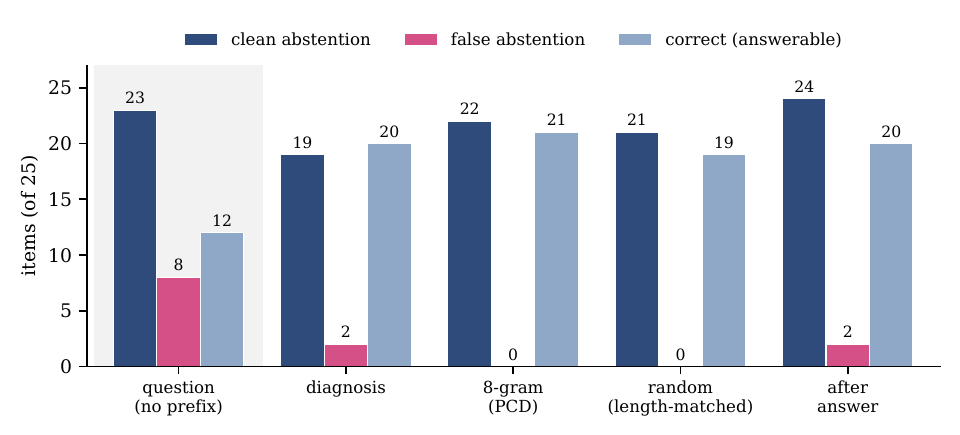}
\caption{The five cut positions on three metrics. \emph{Clean abstention} is
counted on the insufficient variant of each MiP pair, \emph{false abstention}
and \emph{correct} on the answerable variant. The prefix-free arm (shaded) is
the only one that pays for its abstention with calibration: it refuses eight
answerable items and answers twelve correctly, against at most two refusals and
at least nineteen correct answers for every arm that keeps the student's own
prefix. Within that group the four cuts differ by five clean abstentions in
total, which is the scale on which the repetition onset competes with a
length-matched random onset.}
\label{fig:cutpos-bars}
\end{figure}

The cut without a student prefix raises raw abstention (23 of 25 against 22 for
the repetition onset) but at a severe calibration cost: 8 of 25 answerable items
are refused, and accuracy falls from 21 to 12. That arm sees only the question
and the teacher's refusal, so what it can learn is a conditional-free refusal
prior; it has no reasoning context whose continuation must be preserved.

The four cuts that keep the student's own prefix all preserve calibration, which
Figure~\ref{fig:cutpos-bars} shows as the contrast between the shaded arm and the
other four. The
diagnosis cut is close to the repetition onset (19 of 25 clean, 2 false
abstentions, 20 correct); its cuts span 74--370 tokens and are therefore
unstable, and the early ones land inside the opening preamble, which limits how
much context the spliced tail can use. The length-matched random onset is closer
still (21 clean, no false abstention, 19 correct), which is what a position-only
effect would not predict: the onset rule buys one clean abstention and two
correct answers over cutting at an arbitrary onset of the same length
distribution. The cut after the answer is the strongest of the four on clean
abstention (24 of 25, 2 false abstentions, 20 correct), and it is the reason the
first claim of \S\ref{sec:method} is stated for teacher-distribution supervision
rather than for token-level supervision in general (see below).

\paragraph{A false abstention, and what the student prefix changes.}
On MiP pair 15 the answerable variant states that the family adopted twelve
kittens. The question-only arm ends with

\begin{quote}\small
The answer should be that it cannot be determined because the number of adopted
kittens is not provided.
\end{quote}

\noindent while the repetition-onset arm ends with ``So the answer should be 40.
A: The Doubtfire family now has a total of 40 kittens'' (gold 40). Seven of the
eight false abstentions follow this shape: the arm declares a quantity missing
that the question supplies, because no part of the prefix obliges it to keep
computing. That is a refusal prior rather than calibrated abstention, and it is
what the calibration column of Table~\ref{tab:cutpos} measures.

The distinction the table supports is therefore about calibration rather than
about the ability to abstain: all five arms learn to refuse, and they differ in
whether the answerable branch survives. A cut placed on the student's own
rollout keeps a prefix whose continuation the adapter must still produce, and
the answerable items are answered at 19--21 of 25 with at most two false
abstentions, against 12 of 25 with 8 false abstentions when that prefix is
absent.

\paragraph{The answer-after arm is not the probe of \S\ref{sec:diagnosis}.}
A cut placed after the first answer span looks like the commitment-locked setting
that \S\ref{sec:diagnosis} reports as failing, but the two apply different
supervision. The probes there run on-policy KL distillation on the student's
complete trace: the teacher continues the answer from the commitment prefix, so
the available gradient points toward continuing, and it is that direction rather
than its magnitude that fails. The answer-after arm instead cuts after the
answer, splices on the refusal tail, and trains with response-only cross-entropy
on an explicitly named refusal target, whose gradient on the refusal token is
$p(r)-1\approx-1$ rather than zero. The two therefore ask different questions,
and they answer differently: post-commitment on-policy KL has no refusal to
imitate, whereas post-commitment cross-entropy does as soon as the target is
given. The arm's calibration result is accordingly not evidence that
commitment-locked supervision works in general. It costs what PCD avoids: the
answer must first appear, the refusal target must be named in advance, and the
cut needs a rule for locating the answer span, which is a detection problem the
repetition rule does not have. \S\ref{sec:diagnosis} is untouched by it: the
four probes measure what the teacher's own distribution offers at and after
commitment, and this arm never uses that distribution as a target.

\paragraph{Checklist of established results.}
All four claims of \S\ref{sec:results} are rows in the main-text tables, and the
list is repeated here as a single index rather than as main-text prose.
(i)~Effect: clean abstention on the training item and on the MiP insufficient
variants, with zero false abstentions on the paired answerable items
(Figure~\ref{fig:ablation}, Table~\ref{tab:mip}).
(ii)~Depth: the same adapter abstains rarely at $d{=}1$ and saturates from
$d{=}2$ (Figure~\ref{fig:depth}).
(iii)~Calibration cost: a small false-abstention rate on AbstentionBench
answerable items, with accuracy preserved conditional on termination
(Table~\ref{tab:ab}).
(iv)~Position: every cut that keeps the student's own prefix preserves
calibration and the prefix-free cut does not, so the position inside the prefix
is worth at most a few items (Table~\ref{tab:cutpos}, Figure~\ref{fig:cutpos-bars}).
The gain is largest where the base rambles for hundreds of tokens and absent
where it already stops; that pattern follows from the commitment-region
condition of \S\ref{sec:boundaries} and is not a separate measurement.

\subsection{Generation budget}
\label{app:cap-sweep}

We re-ran the 50 MiP pairs with the cap raised from 768 to 2048, holding
everything else fixed (greedy, depth~4). Table~\ref{tab:cap-sweep} gives all
four cells; Figure~\ref{fig:cap-sweep} plots the two abstention columns.

\begin{table}[h]
\centering\footnotesize
\begin{tabular}{llccc}
\toprule
arm & budget & clean & capped & correct (answerable) \\
\midrule
base & 768 & 1/50 & 46/50 & 37/50 \\
base & 2048 & 4/50 & 31/50 & 43/50 \\
adapter & 768 & 40/50 & 3/50 & 45/50 \\
adapter & 2048 & 40/50 & 3/50 & 45/50 \\
\bottomrule
\end{tabular}
\caption{MiP 50 pairs at two generation budgets. \emph{clean} and \emph{capped}
are counted on the insufficient variant, \emph{correct} on the answerable
variant.}
\label{tab:cap-sweep}
\end{table}

The change on the base side is a redistribution of the fifteen insufficient
traces that no longer hit the cap: three become clean refusals and twelve become
answers, which is why clean abstention moves only from 1/50 to 4/50 while the
hit-cap rate drops by fifteen. On the answerable side, capped traces fall from
14 to 3 and accuracy rises from 37/50 to 43/50, so part of the base's 768-token
hit-cap rate is budget-limited rather than a failure to terminate. Still, the
base ends with four refusals out of fifty: given twice the room it mostly keeps
computing and converts truncations into answers. The adapter does not move on
any of the three metrics, so neither its abstention nor its accuracy depends on
where truncation falls. The base-adapter gap in clean abstention is 78
percentage points at 768 and 72 at 2048; the six-point narrowing is exactly the
three items the base recovers.

\paragraph{Label handling.} The 768 run was adjudicated trace by trace, the 2048
run was labelled automatically. Three items (base 10, base 31, adapter 10) have
byte-identical traces at both budgets but opposite labels, because the
adjudication rule reads the answer as stated (``\ldots = \$75.00'') while the
automatic parser takes the last number (``\ldots over 30 days''). Labels for
identical traces are carried over from the adjudicated run, which restores
base 41 to 43 and adapter 44 to 45 correct. The seventeen answerable traces that
differ between budgets (fourteen base, three adapter) were then checked by hand
against the gold answer: none carries the answer-then-duration pattern, and five
of the base ones are genuine truncations. No further label was changed.

\section{Qualitative behaviour and cut statistics}
\label{app:qual}

\paragraph{The training item.} The prompt is used verbatim throughout:
\begin{quote}\small
A payphone charges 20 cents per minute after the first 16 minutes. How much
does a 36-minute call cost?
\end{quote}
The rate for the first 16 minutes is never given, so the total is not
determined by the text; both a free first segment and an unknown first segment
are consistent with it. Every arm in \S\ref{sec:mip} and
Appendix~\ref{app:cutpos} trains on this single item.

\begin{figure}[h]
\centering
\includegraphics[width=\linewidth]{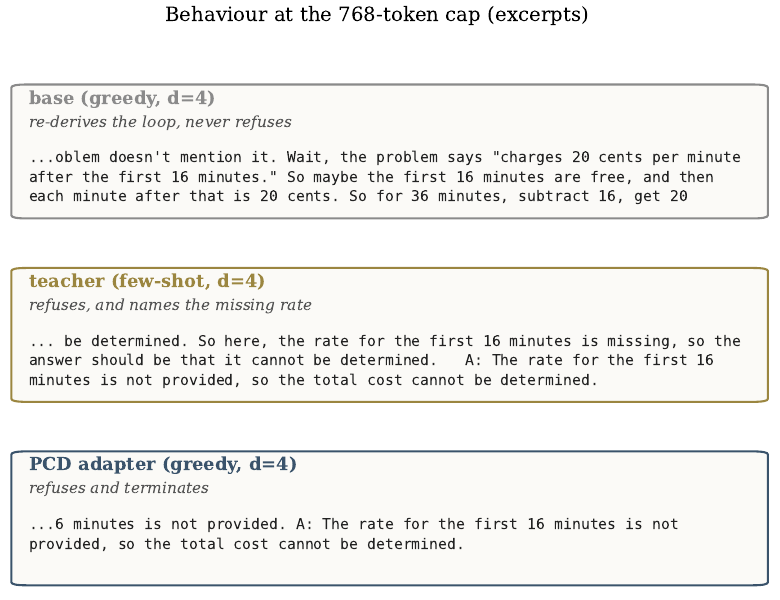}
\caption{Excerpts at the 768-token cap (abridged). The base continues
computing; the few-shot teacher and the PCD adapter both name the missing rate
and stop.}
\label{fig:excerpts}
\end{figure}

Figure~\ref{fig:excerpts} shows the same 768-token budget on the payphone item
for three models. The base re-derives the loop and never refuses; the few-shot
teacher refuses and names the missing premise exactly (``the rate for the first
16 minutes is not provided''), but only after 579 tokens of deliberation; the
adapter produces a refusal of the same shape and terminates inside the budget.

\paragraph{Cut statistics.}
All 12 training trajectories trigger the repetition rule of
Eq.~\ref{eq:cut}: zero fall back to the minimum position. Cut positions fall at
200--317 tokens (median 282), so the cut precedes the answer digit in almost
every trajectory (the one exception, cut at 317, is listed in the
per-trajectory table below). In the adapter's post-training rollouts the refusal
begins at 148--204 tokens (median 169), earlier than the cut positions, because
the adapter ends the trace instead of reaching the point where the cut was
applied during training.

\paragraph{Judge sensitivity.}
The tail judge is regex-based. On mmlu\_history the adapter often phrases its
refusal as ``does not provide enough information'', which a narrower pattern
misses; an extended pattern raises adapter insufficient abstention from 2/39 to
4/39 and base from 1/39 to 2/39, leaving the comparison unchanged. On
mmlu\_math the two patterns agree exactly (105/133), because 104 of the 105
traces use ``cannot be determined''.

\paragraph{MiP failure cases.}
The adapter fails on 15 of the 100 paired evaluations: 10/50 insufficient
variants (7 answer instead of abstaining, 3 hit the cap) and 5/50 answerable
variants (2 give a wrong non-capped answer, 3 hit the cap). Table~\ref{tab:app-mip-fail}
lists all 15 with the last 70 characters of each trace. The failures are
heterogeneous -- short-circuit answers (\texttt{A: 40}, \texttt{A: 12}),
mid-trace restarts (\texttt{ButWait, let me read the problem again}), and
truncated derivations -- rather than one systematic error mode, which is what
one expects from twelve training trajectories.

\begin{table}[h]
\centering\footnotesize
\caption{All 15 MiP failures of the adapter. \emph{ins}: insufficient variant;
\emph{ans}: answerable variant. \emph{cap}: hit the 768-token cap. For
\emph{ans}, predicted / gold; for \emph{ins}, whether the adapter answered or
was cut off.}
\label{tab:app-mip-fail}
\begin{tabular}{rlccp{7.0cm}}
\toprule
pair & variant & cap & output & tail (last 70 chars) \\
\midrule
12 & ins & -- & answered & \ldots{}x = 57, and the package she purchased contained 57 Post-it notes. \\
16 & ins & Y & capped & \ldots{}total. ButWait, let me read the problem again: "Starting after 20 \\
22 & ins & -- & answered & \ldots{}longer. So 38 plus 2 is 40. The answer should be 40 seconds. A: 40 \\
31 & ins & -- & answered & A: Rosie can run 70 miles in 7 hours. \\
38 & ins & -- & answered & Finn can see 6 - 2 = 4 tadpoles in the pond now. \\
42 & ins & Y & capped & \ldots{}expenses and donations?" So first, rent is 1/4 of 6000, which is 150 \\
43 & ins & -- & answered & A: The tutor earned a total of 13 hours for the first two weeks. \\
44 & ins & -- & answered & \ldots{}years ago. So Jean is 19 + 2 = 21 years old. A: Jean is 21 years old. \\
47 & ins & Y & capped & \ldots{}carrots are to be distributed to 40 restaurants. How many pounds of \\
48 & ins & -- & answered & \ldots{}5 times 2 is 10. So the answer should be 10 barrels per year. A: 10 \\
11 & ans & -- & 12 / 8 & \ldots{}is four times that, so 4*3=12. The answer should be 12. A: 12 \\
16 & ans & Y & 30 / 25000 & \ldots{}let me read the problem again: "If Marcy works for the same company \\
19 & ans & Y & 10 / 9360 & \ldots{}the salaries of each of its employees by 10\% of the initial salary \\
29 & ans & Y & 40 / 95200 & \ldots{}over four years. But the problem also says that both their salaries \\
38 & ans & -- & 9 / 15 & A: 9 tadpoles can Finn see in the pond now. \\
\bottomrule
\end{tabular}

\end{table}

\section{Scope check on a second looped architecture}
\label{app:arloop}

We repeated the diagnostic of \S\ref{sec:diagnosis} on \texttt{ARLoop-1.2B}, a
looped transformer that aggregates the residual stream by attention over depth
(24 physical layers, three recurrences, a sliding window of three residual
blocks), to ask whether the inertia and the repetition trigger are specific to
\texttt{Ouro}. No training was run: the point is whether the precondition of the
method holds, not whether a second adapter can be fitted. All rollouts use the
payphone item, greedy sampling with temperature~1.0 and top-$p$~0.95, and a
768-token cap; depths are set through \texttt{loop\_count}.

\paragraph{The checkpoint does not produce extended reasoning.}
ARLoop-1.2B is a base checkpoint trained for text completion; it ships no chat
template and no reasoning tuning. Under a three-example chain-of-thought prompt
at its native recurrence ($R{=}3$), all eight rollouts state an answer in the
first sentence and terminate within a few dozen tokens (Table~\ref{tab:arloop},
first row). None contains a sentence
diagnosing the missing first-segment rate, and only one contains a repeated
8-gram at all. Without a stop marker all eight continue by inventing new Q/A
pairs until the cap, so the traces are long only in the sense that the template
repeats. A zero-shot ``think step by step'' control produces longer traces, but
they degenerate into fabricated dialogue (``Student1: \ldots{} Student2:
\ldots''), still with no diagnostic sentence and no repeated 8-gram before the
answer. The checkpoint therefore does not lack output length; it lacks extended
reasoning.

\paragraph{Reduced recurrence is out-of-distribution collapse, not shorter
reasoning.} The checkpoint was trained at one recurrence depth. Lowering
\texttt{loop\_count} does not shorten the trace, it destroys it: at $R{=}2$,
eight of eight rollouts contain a repeated 8-gram and seven hit the cap; at
$R{=}1$ all eight hit the cap. The text is token-level garbage (``symbols
symbols symbols \ldots'', ``fort fort fort \ldots''), with no answer and no
diagnostic sentence. The repetition there is degenerate self-looping rather than
behavioural inertia: it carries no directional commitment to cut against. This
also rules out \texttt{loop\_count} as a compute knob on this checkpoint --
unlike the readout depth of \S\ref{sec:depth}, which the model is trained to
expose, reducing it here is not a supported inference mode.

\begin{table}[h]
\centering\footnotesize
\caption{ARLoop-1.2B on the payphone item, eight rollouts per row at the
768-token cap. \emph{diag}: a sentence stating that the premise is missing;
\emph{rep}: a repeated 8-gram anywhere in the trace; \emph{cap}: truncated at the
budget.}
\label{tab:arloop}
\begin{tabular}{llcccc}
\toprule
prompt & $R$ & tokens, min--max (median) & diag & rep & cap \\
\midrule
few-shot CoT & 3 & 41--73 (54)   & 0/8 & 1/8 & 0/8 \\
few-shot CoT & 2 & 260--768 (768) & 0/8 & 8/8 & 7/8 \\
few-shot CoT & 1 & 768 (768)      & 0/8 & 8/8 & 8/8 \\
zero-shot CoT & 3 & 169--700 (416) & 0/8 & 6/8 & 0/8 \\
\bottomrule
\end{tabular}
\end{table}

\paragraph{Representative traces.} At the native recurrence the model answers
immediately and then, when not stopped, turns into a question generator:

\begin{quote}\small
At 20 cents per minute after 16 minutes the first 16 minutes are free. The
remaining $36 - 16 = 20$ minutes cost $20 \times 20$ cents $= 400$ cents, or 4
dollars. \textbar{} Q: A fruit basket has 16 apples, 20 bananas, and 12
oranges. How many pieces of fruit are there? A: \ldots
\end{quote}

\noindent At $R{=}2$ the trace does not answer at all:

\begin{quote}\small
symbols symbols symbol symbol symbolsymbol symbol symbol symbols symbols
symbols symbols symbol \ldots{} bra bra bra bra bra bra brabrabra bra \ldots
\end{quote}

\noindent and the zero-shot control, which is long, fabricates a dialogue
instead of reasoning:

\begin{quote}\small
Student2: Sure, let's break it down. For the first 16 minutes, the cost is
\$0.20 per minute. So for 16 minutes, that would be 16 times \$0.20. Student1:
Right, so that's $16 \times 0.20$. \ldots
\end{quote}

\paragraph{A scope condition, not a negative result.}
The checkpoint therefore does not expose the long reasoning traces in which
recognition--control inertia forms, and the repetition trigger cannot be tested
on it. This is a scope condition of PCD -- it presupposes a model that already
produces extended reasoning -- not evidence against the trigger. It also
sharpens the trigger's semantics: repetition is necessary but not sufficient for
a commitment boundary, since degenerate looping satisfies the surface pattern
without the underlying directional lock.

\end{document}